\documentclass[letterpaper]{article} \usepackage{aaai2027}  \usepackage[hyphens]{url}  \usepackage{graphicx}    \usepackage{natbib}  \usepackage{caption} 

\usepackage{booktabs}
\usepackage{amsmath}
\usepackage{amssymb}
\usepackage{subfiles}
\makeatletter
\@ifundefined{ifSubfilesClassLoaded}{  \newcommand{\ifSubfilesClassLoaded}[2]{#2}}{}
\makeatother

\usepackage{multirow}
\usepackage{xcolor}
\usepackage{colortbl}
\usepackage[capitalize,noabbrev]{cleveref}
\newcommand{\sysname}{\textsc{HAWM}}
\newcommand{\drop}[1]{{\color{red!70!black}\scriptsize (#1)}}
\newcommand{\gain}[1]{{\color{blue!65!black}\scriptsize (#1)}}
\newcommand{\graycite}[1]{{\color{black!55}\cite{#1}}}

\title{Height-Aware World Modeling for Continuous Vision-and-Language Navigation}
\author{
    Boning Zhang\textsuperscript{\rm 1,\rm 2},
    Xuan Yao\textsuperscript{\rm 1,\rm 2},
    Chaoyue Ding\textsuperscript{\rm 3}\corresponding,\\
    Yueying Kao\textsuperscript{\rm 3},
    Junyu Gao\textsuperscript{\rm 1,\rm 2}\corresponding,
    Changsheng Xu\textsuperscript{\rm 1,\rm 2,\rm 4}
}
\affiliations{
    \textsuperscript{\rm 1}State Key Laboratory of Multimodal Artificial Intelligence Systems (MAIS),
    Institute of Automation, Chinese Academy of Sciences,
    Beijing, China\\
    \textsuperscript{\rm 2}School of Artificial Intelligence,
    University of Chinese Academy of Sciences (UCAS),
    Beijing, China\\
    \textsuperscript{\rm 3}Institute of Information and Artificial Intelligence Technology,
    Beijing Academy of Science and Technology,
    Beijing, China\\
    \textsuperscript{\rm 4}Peng Cheng Laboratory,
    Shenzhen, China\\
    \{zhangboning2025, yaoxuan2022\}@ia.ac.cn,
    \{dingchaoyue, kaoyueying\}@bjast.ac.cn,
    \{junyu.gao, csxu\}@nlpr.ia.ac.cn
}

\begin{document}

\maketitle

\begin{abstract}
Vision-and-Language Navigation in Continuous Environments (VLN-CE) requires embodied agents to follow language instructions by executing low-level actions in continuous 3D spaces. Despite substantial progress, existing VLN-CE methods are typically trained and evaluated under fixed sensor configurations, implicitly assuming that the embodiment configuration remains unchanged between training and deployment. In practice, camera-height variation introduces systematic geometric shifts in visual observations, leading to inconsistent visual representations and degraded navigation performance. To systematically quantify this problem, we introduce a seven-height evaluation protocol on R2R-CE. Our key insight is to formulate camera-height variation as a vertical embodied action within a unified embodied transition space. Based on this insight, we propose \textbf{Height-Aware World Modeling (HAWM)}, a latent world-modeling framework for robust VLN-CE across camera heights. HAWM decomposes height-aware world modeling into two complementary capabilities: an action-conditioned latent dynamics model that predicts how environment representations evolve under planar and vertical embodied actions, and observed--imagined world-state construction that organizes real and imagined evidence for both observed and prospective states into a common world-state interface without assuming that their evidence is equally reliable. This design enables the agent to reason over available observations and imagined evidence without requiring additional visual inputs at inference. Extensive experiments under the seven-height protocol demonstrate substantially improved robustness across camera heights and consistent gains over multiple VLN-CE backbones.

\end{abstract}

\section{Introduction}
\label{sec:intro}

Vision-and-Language Navigation in continuous environments (VLN-CE) requires embodied agents to follow natural-language instructions by continuously perceiving and modeling their surroundings, reasoning about instruction-conditioned goals, and executing low-level actions to reach a target location. Recent research has increasingly shifted from developing models that perform well in idealized simulation toward building navigation agents that can be deployed on physical robots. Accordingly, evaluation environments have evolved from Habitat-based simulation to more physics-grounded platforms such as Isaac Lab~\cite{issac}, and further toward real-robot experiments. This trend makes robustness to diverse embodiment configurations an  important requirement for practical VLN systems.

\begin{figure}[t!]
    \centering
    \includegraphics[width=\linewidth]{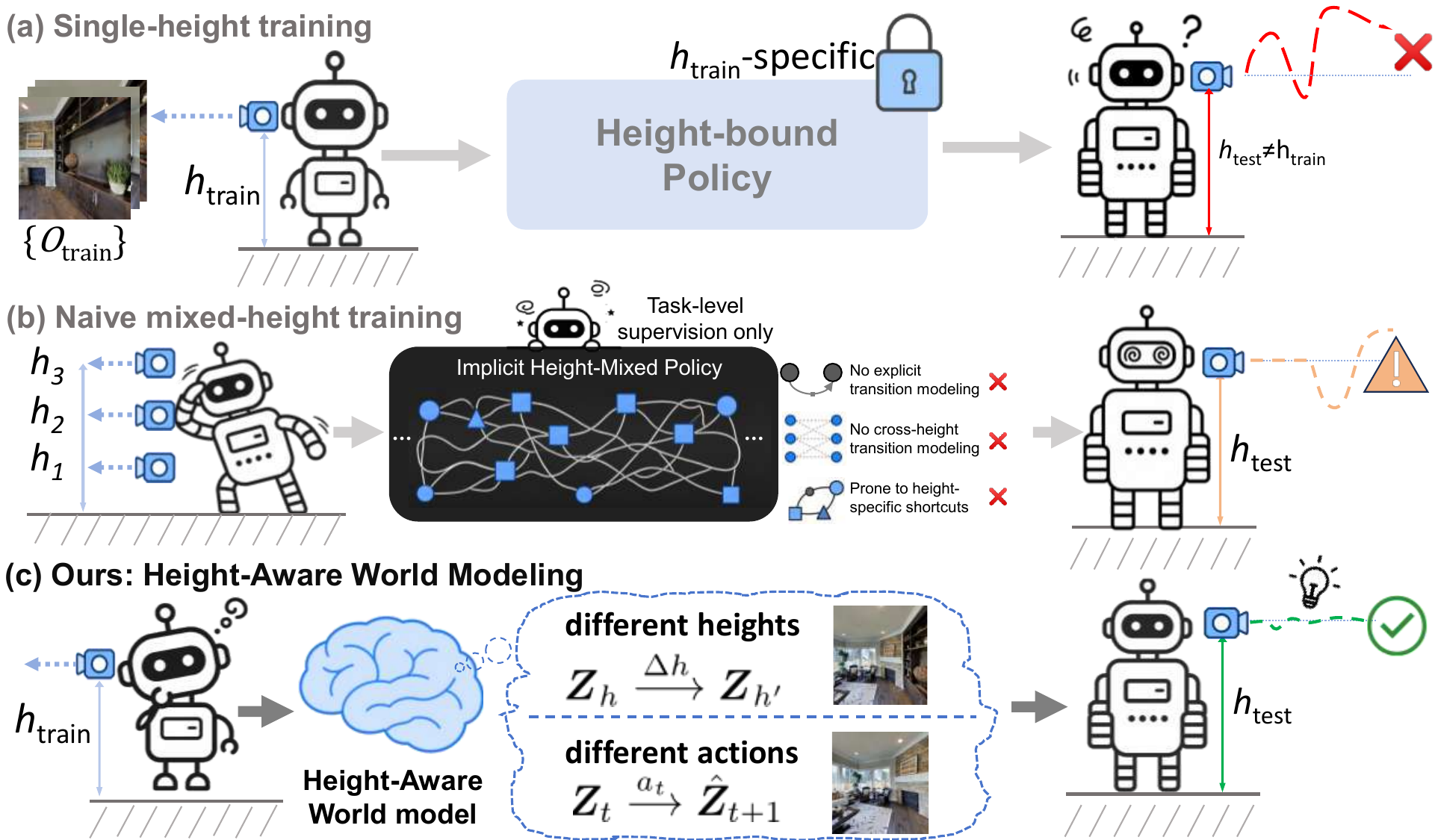}
    \caption{
    Comparison of strategies for handling camera-height variation.
    \textbf{(a)} Single-height training yields a height-bound policy that fails under unseen geometric shifts ($h_{\mathrm{test}}\neq h_{\mathrm{train}}$).
    \textbf{(b)} Naive mixed-height training leaves cross-height correspondences underconstrained by task-level supervision and may fit height-specific shortcuts instead of learning transferable representation transitions.
    \textbf{(c)} Our height-aware world-modeling framework explicitly predicts representation changes across actions and heights, enabling height-consistent and robust navigation.
        }

    \label{fig:teaser}
\end{figure}

Nevertheless, most existing VLN benchmarks and training pipelines assume a fixed embodiment and sensor configuration across training and evaluation. Widely used benchmarks and training resources, including R2R-CE~\cite{vlnce}, RxR-CE~\cite{rxr}, and ScaleVLN~\cite{scalevln}, are largely constructed under fixed sensor parameters. Recent platforms such as VLN-PE and VLNVerse~\cite{vlnpe,vlnverse} extend evaluation to multiple robot embodiments, but primarily focus on categorical differences among legged, wheeled, and humanoid agents. Robustness to continuous variations within the same embodiment category, particularly changes in sensor placement and configuration, therefore remains underexplored.

Among these continuous embodiment factors, camera height is particularly consequential because it systematically changes viewpoint geometry, object visibility, occlusion patterns, and perceived spatial layout.
As illustrated in \cref{fig:teaser}, changing only the camera height can hide instruction-relevant landmarks or alter the perceived spatial relationship between objects, even when the agent position, instruction, and goal remain unchanged.
Such variations are unavoidable in real-world deployment due to differences in robot morphology, sensor mounting, and task requirements.
Current VLN agents are generally optimized for a single camera height (\cref{fig:teaser}(a)). As a result, they suffer substantial performance degradation under camera-height shifts (\cref{tab:height_sensitivity}).
A straightforward remedy is to collect and mix navigation trajectories rendered at multiple heights during training (\cref{fig:teaser}(b)). However, this brute-force strategy mixes observations from different
heights and supervises them only through the downstream navigation
objective, leaving cross-height correspondences underconstrained.
Consequently, the model may fit height-specific shortcuts rather than learn
transferable representation transitions. This motivates a fundamental question: \emph{can a VLN model generalize across camera heights without additional height-specific fine-tuning?}

Inspired by the predictive capabilities of latent world models, we introduce
a new perspective on camera-height generalization: camera-height variation
can be formulated as a vertical embodied action and unified with the planar
navigation actions of translation and rotation.
Under this unified action space, robust navigation requires modeling how the
environment representation evolves under both conventional navigation
motions and changes in sensor height.
Based on this insight, we propose \textbf{Height-Aware World Modeling
(HAWM)}, a latent world-modeling framework for height-robust VLN.
HAWM decomposes height-aware world modeling into two complementary capabilities.
An action-conditioned latent dynamics model learns how latent environment representations evolve under planar and vertical embodied actions, thereby expanding the set of states the agent can imagine.
Observed--imagined world-state construction then takes these predicted latents together with available observations and resolves their asymmetric evidence structures by converting them into a common, reliability-aware world-state interface for both observed and prospective states.
This design enables the agent to reason over available observations and imagined evidence in a unified state space without requiring additional visual inputs.

To systematically evaluate camera-height robustness, we extend R2R-CE with a seven-height evaluation protocol covering a broad range of sensor heights. Our evaluation reveals substantial performance degradation when existing VLN agents are deployed at heights different from those used during training. In contrast, HAWM consistently improves navigation robustness across camera heights and generalizes to camera heights unseen during downstream policy training. These gains are achieved without additional visual inputs or height-specific fine-tuning.

Our main contributions are summarized as follows:

\begin{itemize}
\item We identify camera-height variation as an important yet underexplored embodiment-generalization problem in VLN-CE and introduce a seven-height evaluation protocol to systematically quantify its impact on navigation.

\item  We formulate camera-height variation as a vertical embodied action and propose \textbf{Height-Aware World Modeling (HAWM)} for robust VLN across camera heights. HAWM comprises an action-conditioned latent dynamics model that predicts representation changes under unified embodied state transitions, and observed--imagined world-state construction that organizes real and imagined evidence for observed and prospective states into a common, reliability-aware world-state interface.

\item Extensive experiments across camera heights and VLN backbones demonstrate consistent improvements in navigation robustness and generalization to camera heights unseen during policy training, without requiring additional observations or height-specific adaptation.

\end{itemize}

\section{Related Work}

\subsection{\protect\parbox[t]{214pt}{\raggedright Latent World Models for Vision-and-\\Language Navigation}}

Vision-and-Language Navigation in continuous environments (VLN-CE)~\cite{vlnce} requires agents to update environment representations as they act.
Representative VLN-CE systems construct topological, bird's-eye-view, or volumetric spatial representations for planning, as in ETPNav~\cite{etpnav}, BEV-BERT~\cite{bevbert}, and ETP-R1~\cite{etpr1}.
Beyond such navigators, latent world models learn action-conditioned transitions in compressed feature spaces rather than reconstructing future pixels~\cite{dreamerv2,vjepa2_1}.
Recent studies leverage world models for embodied reasoning, predictive planning, and online adaptation~\cite{beea,navmorph,navforesee,p3nav,sc2wm,yao2026causal}.
These approaches typically forecast future observations, actions, or short-horizon trajectories under a fixed sensor configuration.
In contrast, \sysname{} treats camera-height change as a vertical embodied action within a unified action-conditioned latent dynamics model, and uses observed--imagined world-state construction to organize real and imagined evidence for both observed and prospective states---rather than predicting future RGB frames or actions alone.

\subsection{Cross-Embodiment Generalization for Navigation}

Navigation agents trained in simulation often overfit to embodiment-specific visual and dynamics cues, resulting in poor transfer to real-world environments~\cite{kadian2020sim2real}. Domain randomization~\cite{sadeghi2016cad2rl,habitat}, environment editing~\cite{envedit}, observation mixing~\cite{Liu2021VisionLanguageNW}, and domain adaptation~\cite{gao2024tcpl,fstta} improve robustness to distribution shifts, while RobustNav~\cite{chattopadhyay2021robustnav} evaluates navigation under visual and dynamics corruptions. Recent methods further improve sim-to-real transfer through 3D feature fields~\cite{3dff} or large vision-language-action models~\cite{Huang2025MobileVLAR1RV}. At the embodiment level, RING~\cite{eftekhar2024ring} trains policies across large-scale randomized camera and robot configurations to enable zero-shot transfer across platforms. However, existing studies mainly address appearance corruptions, dynamics variations, or coarse platform-level differences, without explicitly modeling the structured representation shifts induced by continuous camera-height variation within the same embodiment.

\section{Method}
\label{sec:method}

We propose Height-Aware World Modeling (\sysname), a latent world-modeling
framework for vision-and-language navigation under camera-height variations.
We formulate camera-height variation as a \emph{vertical embodied action}
and unify it with planar translation and rotation in a common embodied action
space.
Within this unified formulation, \sysname{} predicts latent environment
transitions and converts observed and predicted evidence into a common
world-state interface for navigation.

\begin{figure*}[t]
    \centering
    \includegraphics[width=\linewidth]{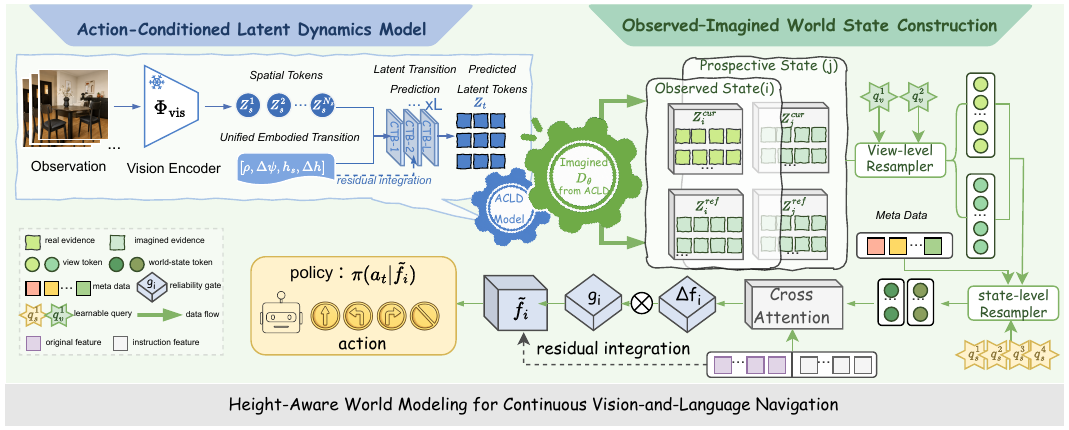}
    \caption{
    Overview of \sysname{}.
    An action-conditioned latent dynamics model predicts representation changes under planar and vertical embodied actions.
    Observed--imagined world-state construction organizes real and imagined evidence for observed and prospective states into a common world-state interface.
    }
    \label{fig:method_overview}
\end{figure*}

As illustrated in Figure~\ref{fig:method_overview}, \sysname{} consists of
two tightly coupled components.
First, an \emph{action-conditioned latent dynamics model} serves as the
predictive core, modeling representation transitions under planar and
vertical embodied actions and generating counterfactual latent evidence.
Second, \emph{observed--imagined world-state construction} combines these
predictions with available observations, organizes the heterogeneous
evidence for observed and prospective states into fixed-size world-state
tokens, and selectively integrates them according to transition difficulty.

\subsection{Action-Conditioned Latent Dynamics}
\label{subsec:latent_world_model}

\paragraph{Latent visual representation.}
To formalize height change as an embodied transition, we denote a \emph{source} state $s$ and a \emph{target} state $t$, each specified by ground-plane pose and camera height.
Given an RGB observation $\boldsymbol{I}_s$ at source state $s$, a frozen
pretrained visual encoder $\Phi_{\mathrm{vis}}$ extracts a set of dense
spatial tokens:
\begin{equation}
    \boldsymbol{Z}_s
    =
    \Phi_{\mathrm{vis}}(\boldsymbol{I}_s)
    \in \mathbb{R}^{N_z\times d_z},
    \label{eq:visual_encoding}
\end{equation}
where $N_z$ is the number of spatial tokens and $d_z$ is their latent
dimension. The encoder remains frozen during both dynamics pretraining
and downstream navigation, providing a stable representation space for
learning transitions between environment states. The specific encoder and
tokenization details are provided in the implementation details.

This latent space preserves spatially structured visual information while avoiding the computational cost and ambiguity of pixel-level image prediction.
Accordingly, the dynamics model predicts how $\boldsymbol{Z}_s$ evolves under embodied actions rather than generating RGB at the pixel level.

\paragraph{Unified embodied transition.}
We describe a local transition from source state $s$ to target state $t$ using
\begin{equation}
    \boldsymbol{c}_{s\rightarrow t}
    =
    [\rho,\Delta\psi,h_s,\Delta h],
    \qquad
    \Delta h=h_t-h_s,
    \label{eq:transition_condition}
\end{equation}
where $\rho$ denotes the forward displacement, $\Delta\psi$ denotes the relative heading change, and $h_s$ and $h_t$ denote the source and target camera heights, respectively.
The first two variables describe conventional embodied motion on the horizontal plane, whereas $\Delta h$ describes an embodied action along the vertical direction.
We additionally retain the absolute source height $h_s$, because an identical vertical displacement may produce substantially different visual changes when applied at different height ranges.
For instance, raising the camera from below to above a tabletop may reveal a large amount of previously occluded scene content, whereas applying the same displacement from an already elevated viewpoint may result in only minor visual changes.

Although we formulate $\Delta h$ as a vertical embodied action, the physical camera does not need to change its height during actual navigation.
Instead, this action is applied counterfactually by the dynamics model to predict the representation that would be observed at the resulting camera height.

\paragraph{Latent transition prediction.}
The transition condition is first encoded using learnable embeddings and is then injected into every action-conditioned Transformer block.
This allows the condition to continuously modulate the intermediate features throughout the predictor, rather than influencing the prediction only at the input layer.

Given the source latent representation and the transition condition, an action-conditioned latent dynamics model $D_{\theta}$ estimates the target-state latent through a residual formulation:
\begin{equation}
    \widehat{\boldsymbol{Z}}_t
    =
    D_{\theta}
    \left(
    \boldsymbol{Z}_s,
    \boldsymbol{c}_{s\rightarrow t}
    \right)
    =
    \boldsymbol{Z}_s
    +
    \Delta\boldsymbol{Z}_{\theta}
    \left(
    \boldsymbol{Z}_s,
    \boldsymbol{c}_{s\rightarrow t}
    \right).
    \label{eq:latent_transition}
\end{equation}
The residual design preserves the scene content shared between the source and target states, while the incremental term
$\Delta\boldsymbol{Z}_{\theta}$ models representation changes induced by agent translation, heading rotation, and sensor-height variation.

This unified formulation covers three types of state transitions.
When $\rho=\Delta\psi=0$, the model predicts a pure camera-height transition.
When $\Delta h=0$, it predicts a conventional navigation transition under translation and rotation.
When both horizontal motion and vertical displacement are present, the model predicts their joint effect on the resulting environment representation.

\paragraph{Dynamics pretraining.}
We construct source--target latent pairs from RGB observations rendered in MP3D scenes.
Each training sample contains a source observation, a target observation, and the transition condition connecting their corresponding states.
Both observations are encoded by the same frozen visual encoder, and only the
action-conditioned predictor is optimized:
\begin{equation}
    \mathcal{L}_{\mathrm{WM}}
    =
    \left\|
    D_{\theta}
    \left(
    \boldsymbol{Z}_s,
    \boldsymbol{c}_{s\rightarrow t}
    \right)
    -
    \boldsymbol{Z}_t
    \right\|_2^2,
    \qquad
    \boldsymbol{Z}_t
    =
    \Phi_{\mathrm{vis}}(\boldsymbol{I}_t).
    \label{eq:wm_loss}
\end{equation}
After pretraining, both the visual encoder and the dynamics model remain
frozen during downstream navigation training.
Implementation details of dynamics pretraining, including data generation,
transition sampling, and optimization, are provided in the supplementary material.

\subsection{Observed--Imagined World-State Construction}
\label{subsec:world_representation}

The dynamics model produces heterogeneous environment evidence for two types of navigation states: \emph{observed states}, for which real visual observations are available, and \emph{prospective states}, whose visual evidence is imagined for candidate locations that have not yet been visited.
Although their evidence is obtained differently, we organize both using the same two-slot structure---current-height evidence paired with reference-height evidence---thereby placing observed and prospective states in a common world-state interface without assuming that their evidence is equally reliable.

\paragraph{Observed--imagined evidence construction.}
Let $h_c$ denote the agent's camera height, $h_{\mathrm{ref}}$ a shared reference height, and $\boldsymbol{Z}^{\mathrm{obs}}$ the latent of its current observation.
For any navigation state, we collect the same two-slot evidence set
$\mathcal{E}=\{\boldsymbol{Z}^{\mathrm{cur}},\boldsymbol{Z}^{\mathrm{ref}}\}$,
instantiated for an observed state $i$ and a prospective state $j$ as
\begin{equation}
    \begin{aligned}
    \boldsymbol{Z}_{i}^{\mathrm{cur}}
    &=
    \Phi_{\mathrm{vis}}(\boldsymbol{I}_i),
    \\
    \boldsymbol{Z}_{i}^{\mathrm{ref}}
    &=
    D_{\theta}\!\left(
    \boldsymbol{Z}_{i}^{\mathrm{cur}},
    [0,0,h_c,h_{\mathrm{ref}}-h_c]
    \right),
    \\[1mm]
    \boldsymbol{Z}_{j}^{\mathrm{cur}}
    &=
    D_{\theta}\!\left(
    \boldsymbol{Z}^{\mathrm{obs}},
    [\rho_j,\Delta\psi_j,h_c,0]
    \right),
    \\
    \boldsymbol{Z}_{j}^{\mathrm{ref}}
    &=
    D_{\theta}\!\left(
    \boldsymbol{Z}^{\mathrm{obs}},
    [\rho_j,\Delta\psi_j,h_c,h_{\mathrm{ref}}-h_c]
    \right),
    \end{aligned}
    \label{eq:evidence_instantiation}
\end{equation}
where $\boldsymbol{I}_i$ is the RGB observation at state $i$ and $(\rho_j,\Delta\psi_j)$ is the planar action leading to state $j$.
Observed states thus mix real and height-predicted evidence, whereas prospective states are constructed entirely by action-conditioned imagination.
We write $\mathcal{E}_i$ for the evidence set of an arbitrary navigation state $i$ (observed or prospective) in what follows.

\paragraph{Heterogeneous evidence tokenization.}
Each latent evidence item contains a dense sequence of spatial tokens.
Directly passing all such tokens to the navigation backbone would incur
substantial computational cost and make the representation interface depend
on the number of available evidence sources.
We therefore construct fixed-size world-state tokens using two hierarchical
learned-query cross-attention resamplers.
In each resampler, a fixed set of learnable queries attends to a
variable-length context, followed by a feed-forward network and residual
updates.

The first stage independently summarizes each of the two evidence items in $\mathcal{E}_i$.
Let $\ell\in\{\mathrm{cur},\mathrm{ref}\}$ index current- and reference-height evidence, and write $\boldsymbol{Z}_{i}^{\ell}$ for the corresponding latent.
We project it to a shared feature space and add spatial patch embeddings $\boldsymbol{P}^{\mathrm{patch}}$:
\begin{equation}
    \boldsymbol{U}_{i}^{\ell}
    =
    R_{\mathrm{view}}
    \left(
        \operatorname{Proj}(\boldsymbol{Z}_{i}^{\ell})
        +
        \boldsymbol{P}^{\mathrm{patch}}
    \right).
    \label{eq:view_resampling}
\end{equation}
Here, the learned queries selectively summarize the spatial content within
one evidence source without prematurely mixing information across different
views, heights, or prediction types.
We then inject structured metadata into each compressed evidence item,
yielding
$\widetilde{\boldsymbol{U}}_{i}^{\ell}
=
\boldsymbol{U}_{i}^{\ell}
+
\boldsymbol{M}_{i}^{\ell}$,
where $\boldsymbol{M}_{i}^{\ell}$ encodes the navigation-state type, evidence source, camera height,
transition action, and viewing direction.
In particular, its source-type component distinguishes real observations,
height-imagined evidence, future-state imagination, and joint
future-and-height imagination.
Injecting this information between the two resampling stages allows the
subsequent aggregation to reason not only about visual content, but also
about where each piece of evidence originates and how that evidence is produced.

The second stage aggregates both evidence items of state
$i$ into a fixed-size world representation:
\begin{equation}
    \boldsymbol{X}_i
    =
    R_{\mathrm{state}}
    \left(
        \left\{
            \widetilde{\boldsymbol{U}}_{i}^{\ell}
        \right\}_{\ell\in\{\mathrm{cur},\mathrm{ref}\}}
    \right).
    \label{eq:world_tokens}
\end{equation}
The first stage performs efficient spatial summarization within each evidence
slot, whereas the second performs cross-source reasoning over observed and
imagined information.
This hierarchical design avoids directly attending to all dense patches
while producing a compact, architecture-independent interface for both
observed and prospective navigation states.

\paragraph{Reliability-aware navigation integration.}
The constructed world-state tokens complement, rather than replace, the
task-specific representation maintained by the navigation backbone.
For each navigation state $i$, we form an instruction-conditioned query from
its original representation $\boldsymbol{f}_i$, the global instruction
representation $\bar{\boldsymbol{x}}$, and its positional embedding $\boldsymbol{p}_i$.
Cross-attention retrieves a world-state update and projects it back to the
backbone feature dimension:
\begin{equation}
\begin{aligned}
    \boldsymbol{q}_i
    &=
    \operatorname{LN}(\boldsymbol{f}_i)
    +
    \bar{\boldsymbol{x}}
    +
    \boldsymbol{p}_i,\\
    \Delta\boldsymbol{f}_i
    &=
    \operatorname{Proj}
    \left(
        \operatorname{CrossAttn}
        \left(
            Q=\boldsymbol{q}_i,\,
            K=\boldsymbol{X}_i,\,
            V=\boldsymbol{X}_i
        \right)
    \right).
\end{aligned}
\label{eq:world_evidence_retrieval}
\end{equation}

Because imagined evidence may become less reliable for difficult
transitions, we use a lightweight learned gate to control the retrieved
update.
The gate jointly considers the original navigation feature, the retrieved
world-state update, a learnable state-type embedding $\boldsymbol{e}^{\mathrm{type}}_i$
(observed vs.\ prospective), and the transition magnitude
$\boldsymbol{d}^{\mathrm{rel}}_i
=
[|\rho_i|,|\Delta\psi_i|,|\Delta h_i|]$:
\begin{equation}
\begin{aligned}
    g_i
    &=
    \sigma\!\left(
        G_{\gamma}
        \left(
            [\boldsymbol{f}_i;
             \Delta\boldsymbol{f}_i;
             \boldsymbol{e}^{\mathrm{type}}_i;
             \boldsymbol{d}^{\mathrm{rel}}_i]
        \right)
    \right),\\
    \widetilde{\boldsymbol{f}}_i
    &=
    \operatorname{LN}
    \left(
        \boldsymbol{f}_i
        +
        \alpha_{\tau(i)}
        g_i
        \Delta\boldsymbol{f}_i
    \right).
    \label{eq:reliability_fusion}
\end{aligned}
\end{equation}
Here, $\alpha_{\tau(i)}$ is a learnable LayerScale parameter associated with
the state type.
We initialize the residual branch conservatively, including a negative gate
bias, so that the navigation policy gradually learns when the constructed
world state is useful instead of relying on imagined evidence from the
beginning of training.
This mechanism is particularly important for prospective states, whose
world-state tokens are constructed entirely from latent predictions.

\paragraph{Training and inference.}
During downstream navigation training, the visual encoder and the latent dynamics model remain frozen.
We optimize the view- and state-level resamplers, the instruction-conditioned integration module, the transition-aware gate, and the components designated as trainable by the underlying navigation framework.
The resulting height-aware representations $\widetilde{\boldsymbol{f}}_i$ are consumed by the navigator via $\pi(a_t\mid\widetilde{\boldsymbol{f}}_i)$; \sysname{} supplies height-aware world-state representations and does not redesign the action space or decision head.
At inference, reference-height and prospective evidence are generated entirely in latent space from the observations already available to the navigator, requiring no paired multi-height observations, additional cameras, or simulator access.

\section{Experiments}
\label{sec:experiments}

\noindent\textbf{Datasets and evaluation protocols.}
We conduct our primary evaluation on R2R-CE~\cite{vlnce}.
To systematically assess robustness to camera-height variation, we retain the original episode specifications, instructions, and navigation goals while modifying only the camera height.
Specifically, each agent is evaluated at seven relative height offsets,
$\delta h \in \{-0.75,-0.50,-0.25,0,+0.25,+0.50,+0.75\}$~m,
with respect to the default camera height $h_0{=}1.25$~m, such that $h=h_0+\delta h$.
We additionally evaluate on VLN-PE~\cite{vlnpe}, a physically realistic VLN benchmark that extends Matterport3D with an additional scene, and on VLNVerse~\cite{vlnverse}, which provides 263 new interactive 3D home scenes with independent geometry and visual appearance.
On both benchmarks, we transfer models trained on R2R-CE in a zero-shot setting using the Unitree H1 (Physical) embodiment, whose camera optical center is nominally about $1.77$~m above the ground and thus provides a strong upward height-shift verification relative to the default height.

\noindent\textbf{Metrics.}
We report trajectory length (TL) and navigation error (NE) as lower-is-better path metrics, and success rate (SR) and success weighted by path length (SPL) as primary success metrics.
On R2R-CE under the seven-height protocol, we further report Avg.\ SR and Avg.\ SPL averaged over all seven heights, as well as Severe SR and Severe SPL averaged over the four large offsets satisfying $|\delta h|\geq0.50$~m.
For VLN-PE and VLNVerse, we additionally report fall rate (FR) and stuck rate (StR), which measure physically induced failure modes under physics-based embodiment simulation.

\noindent\textbf{Implementation details.}
We instantiate the frozen visual encoder $\Phi_{\mathrm{vis}}$ with a
V-JEPA~2.1 ViT-B/16 encoder~\cite{vjepa2_1}.
RGB observations are encoded at a resolution of $384{\times}384$,
producing $N_z{=}576$ spatial tokens of dimension $d_z{=}768$ arranged on a
$24{\times}24$ patch grid.
The shared reference height is set to the default R2R-CE camera height,
$h_{\mathrm{ref}}=h_0=1.25$~m.
Each navigation state is summarized by $N_x{=}4$ world-state tokens of dimension
$d_x{=}384$.
We use AdamW with a learning rate of $1{\times}10^{-5}$ and train with DAgger-based imitation learning until convergence in PyTorch on four RTX~4090 GPUs.

\subsection{Height Sensitivity of Existing VLN-CE Methods}
\label{subsec:height_sensitivity}

We first quantify the impact of camera-height variation on representative
VLN-CE methods using their released checkpoints.
\Cref{tab:height_sensitivity} reports the performance averaged across the
proposed seven-height evaluation protocol, with the change relative to the
default camera height shown in parentheses; complete per-height results are
provided in the supplementary material.
Camera-height variation consistently degrades the success-oriented metrics
of all evaluated methods, with average SR and SPL dropping by
$2.8$--$7.3$ and $2.6$--$8.1$ points, respectively.
Notably, large-model-based approaches are also affected: Uni-NaVid,
NaVIDA, and JanusVLN all exhibit clear performance degradation under the
seven-height evaluation protocol, and performance degradation becomes
pronounced under large camera-height offsets.

\begin{table}[t]
\centering
\small
\setlength{\tabcolsep}{3.2pt}
\resizebox{\columnwidth}{!}{
\begin{tabular}{lcccc}
\toprule
Method
& \cellcolor{red!10} TL $\downarrow$
& \cellcolor{red!10} NE $\downarrow$
& \cellcolor{black!8} SR $\uparrow$
& \cellcolor{black!8} SPL $\uparrow$ \\
\midrule

Uni-NaVid~\graycite{uninavid}
& 9.35 \drop{+0.06}
& 5.17 \drop{+0.02}
& 49.0 \drop{-3.3}
& 44.6 \drop{-3.6} \\

NaVIDA~\graycite{navida}
& 11.29 \drop{+0.69}
& 5.06 \drop{+0.56}
& 54.7 \drop{-5.9}
& 47.8 \drop{-6.2} \\

JanusVLN~\graycite{janusvln}
& 10.05 \drop{+0.18}
& 5.10 \drop{+0.20}
& 55.6 \drop{-3.0}
& 51.3 \drop{-3.5} \\

\midrule

g3D-LF~\graycite{g3d}
& 18.55 \gain{-0.28}
& 5.94 \drop{+0.05}
& 44.5 \drop{-2.8}
& 33.3 \drop{-2.6} \\

MonoVLN~\graycite{monovln}
& 14.69 \drop{+0.60}
& 5.05 \drop{+0.52}
& 49.7 \drop{-6.1}
& 39.3 \drop{-5.5} \\

ETPNav~\graycite{etpnav}
& 10.71 \drop{+0.87}
& 5.28 \drop{+0.41}
& 49.7 \drop{-5.2}
& 41.6 \drop{-5.9} \\

BEV-BERT~\graycite{bevbert}
& 14.47 \drop{+1.19}
& 5.03 \drop{+0.40}
& 53.0 \drop{-6.2}
& 42.8 \drop{-6.3} \\

ETP-R1~\graycite{etpr1}
& 12.92 \drop{+1.17}
& 4.79 \drop{+0.60}
& 55.8 \drop{-7.3}
& 46.3 \drop{-8.1} \\

\bottomrule
\end{tabular}
}
\caption{
Height sensitivity of existing methods on R2R-CE.
Each entry reports the mean performance across seven camera heights,
with the change relative to the default height shown in parentheses.
Red and blue denote degradation and improvement, respectively.
}
\label{tab:height_sensitivity}
\end{table}

\subsection{Main Results under the Seven-Height Evaluation Protocol}
\label{subsec:main_results}

\begin{table}[t]
\centering
\small
\setlength{\tabcolsep}{2.8pt}
\resizebox{\columnwidth}{!}{\begin{tabular}{lcccccc}
\toprule
Method
& \cellcolor{red!10} TL $\downarrow$
& \cellcolor{red!10} NE $\downarrow$
& \cellcolor{black!8} Avg.\ SR $\uparrow$
& \cellcolor{black!8} Avg.\ SPL $\uparrow$
& \cellcolor{blue!8} Severe SR $\uparrow$
& \cellcolor{blue!8} Severe SPL $\uparrow$ \\
\midrule

Uni-NaVid
& 9.35
& 5.17
& 49.0
& 44.6
& 47.0
& 42.5 \\

NaVIDA
& 11.29
& 5.06
& 54.7
& 47.8
& 50.8
& 43.8 \\

JanusVLN
& 10.05
& 5.10
& 55.6
& 51.3
& 53.0
& 48.5 \\

\midrule

g3D-LF
& 18.55
& 5.94
& 44.5
& 33.3
& 43.4
& 32.4 \\

\rowcolor{black!4}
MonoVLN
& 14.69
& 5.05
& 49.7
& 39.3
& 46.1
& 36.1 \\

\rowcolor{black!4}
\textbf{\sysname{} (MonoVLN)}
& \textbf{14.13}
& \textbf{5.01}
& \textbf{50.5}
& \textbf{40.7}
& \textbf{48.6}
& \textbf{38.7} \\

\midrule

ETPNav
& 10.71
& 5.28
& 49.7
& 41.6
& 46.2
& 37.5 \\

\addlinespace[2pt]
\rowcolor{black!4}
BEV-BERT
& 14.47
& 5.03
& 53.0
& 42.8
& 49.6
& 39.3 \\

\rowcolor{black!4}
\textbf{\sysname{} (BEV-BERT)}
& \textbf{13.77}
& \textbf{4.79}
& \textbf{55.1}
& \textbf{44.1}
& \textbf{53.1}
& \textbf{41.4} \\

\addlinespace[2pt]
\rowcolor{black!4}
ETP-R1
& 12.92
& 4.79
& 55.8
& 46.3
& 51.7
& 41.8 \\

\rowcolor{black!4}
\textbf{\sysname{} (ETP-R1)}
& \textbf{12.74}
& \textbf{4.57}
& \textbf{57.6}
& \textbf{48.5}
& \textbf{54.9}
& \textbf{45.5} \\

\bottomrule
\end{tabular}}
\caption{
Comparison on R2R-CE \texttt{val\_unseen} under the seven-height
evaluation protocol.
TL, NE, Avg.\ SR, and Avg.\ SPL are averaged across all seven heights;
Severe SR and SPL are averaged over the four large offsets satisfying
$|\delta h|\geq0.50$~m.
}
\label{tab:sota_model}
\end{table}

As shown in \cref{tab:sota_model}, we compare \sysname{} with representative VLN-CE methods on the R2R-CE \texttt{val\_unseen} split under the seven-height evaluation protocol.
Horizontal lines partition the table into three blocks: the first contains large model-based methods that take RGB images as input ($>$3B parameters); the second and third contain task-specific smaller models ($<$1B) that take monocular RGB-D and panoramic RGB-D inputs, respectively.
The highlighted rows provide controlled comparisons between VLN-CE navigation backbones and their \sysname{}-enhanced counterparts.

Across all seven camera heights, applying \sysname{} to ETP-R1 improves SR from 55.8 to 57.6 and SPL from 46.3 to 48.5, corresponding to gains of 1.8 and 2.2 percentage points, respectively.
Meanwhile, NE decreases from 4.79 to 4.57 while trajectory length remains largely comparable.
The improvements become more pronounced under severe camera-height shifts:
\sysname{} increases severe-shift SR and SPL by 3.2 and 3.7 percentage points, respectively.
Applying \sysname{} to BEV-BERT yields similar trends, with Avg.\ SR/SPL rising by 2.1/1.3 percentage points and Severe SR/SPL by 3.5/2.1.
On the monocular MonoVLN backbone, we likewise observe consistent gains: Avg.\ SR/SPL improve by 0.8/1.4, and Severe SR/SPL by 2.5/2.6.
In particular, the gains are relatively limited near the nominal camera configuration, but increase substantially as the height offset grows, verifying that the height-aware design of \sysname{} effectively addresses camera-height shifts.
Detailed results at each individual camera height, together with qualitative visualizations of navigation under camera-height variation, are provided in the supplementary material.

\subsection{Analysis and Ablation Studies}
\label{subsec:further_analysis}

\begin{table}[t]
\centering
\small
\setlength{\tabcolsep}{2.2pt}
\resizebox{\columnwidth}{!}{\begin{tabular}{lcccccc}
\toprule
Method
& \cellcolor{red!10} TL $\downarrow$
& \cellcolor{red!10} NE $\downarrow$
& \cellcolor{black!8} Avg.\ SR $\uparrow$
& \cellcolor{black!8} Avg.\ SPL $\uparrow$
& \cellcolor{blue!8} Severe SR $\uparrow$
& \cellcolor{blue!8} Severe SPL $\uparrow$ \\
\midrule

ETP-R1
& 12.92
& 4.79
& 55.8
& 46.3
& 51.7
& 41.8 \\

ETP-R1 + \texttt{HtAug}
& 17.86
& 4.59
& 56.6
& 44.4
& 53.2
& 39.2 \\

ETP-R1 + V-JEPA
& 13.01
& 4.67
& 56.2
& 47.3
& 53.3
& 44.1 \\

\rowcolor{black!4}
\textbf{\sysname{}}
& \textbf{12.74}
& \textbf{4.57}
& \textbf{57.6}
& \textbf{48.5}
& \textbf{54.9}
& \textbf{45.5} \\

\bottomrule
\end{tabular}}
\caption{
Comparison with alternative adaptation strategies on R2R-CE
\texttt{val\_unseen} under the seven-height evaluation protocol.
All variants use the same ETP-R1 backbone.
TL, NE, Avg.\ SR, and Avg.\ SPL are averaged across all seven heights;
Severe SR and SPL are averaged over the four large offsets satisfying
$|\delta h|\geq0.50$~m.
}
\label{tab:strategy_comparison}
\end{table}

We further analyze \sysname{} from two perspectives.
First, we compare it with simpler strategies for adapting ETP-R1 to camera-height variation, including height-augmented training and direct fusion of frozen V-JEPA features.
Second, we conduct component-wise ablations to evaluate the action-conditioned latent dynamics model and the key designs in observed--imagined world-state construction.

\paragraph{Comparison with alternative adaptation strategies.}
We compare four ETP-R1 variants: the original backbone, height-augmented training (\texttt{HtAug}), direct V-JEPA feature fusion, and the complete \sysname{} framework.
For \texttt{HtAug}, navigation training randomly mixes trajectories rendered at one of the seven heights defined by the evaluation protocol with equal probability.
Despite access to multi-height navigation observations, \texttt{HtAug} provides only a modest Avg.\ SR improvement and substantially degrades SPL, indicating that task-level height mixing alone does not reliably produce height-consistent navigation behavior.
Moreover, its TL increases substantially (12.92$\rightarrow$17.86) and SPL drops on both average (46.3$\rightarrow$44.4) and severe-shift (41.8$\rightarrow$39.2) settings, indicating less efficient trajectories.
The direct-fusion variant simply projects frozen V-JEPA features to the navigator feature dimension and injects them, without action-conditioned latent prediction.
As shown in \cref{tab:strategy_comparison}, direct V-JEPA fusion improves Avg.\ SR/SPL to 56.2/47.3 and Severe SR/SPL to 53.3/44.1, yet still underperforms the full framework on all success metrics.
The remaining gap indicates that simply injecting frozen visual features is insufficient.

\paragraph{Component ablations.}

\begin{table}[t]
\centering
\small
\setlength{\tabcolsep}{2.4pt}
\renewcommand{\arraystretch}{1.05}
\resizebox{\columnwidth}{!}{\begin{tabular}{lcccccc}
\toprule
Setting
& \cellcolor{red!10} TL $\downarrow$
& \cellcolor{red!10} NE $\downarrow$
& \cellcolor{black!8} Avg.\ SR $\uparrow$
& \cellcolor{black!8} Avg.\ SPL $\uparrow$
& \cellcolor{blue!8} Severe SR $\uparrow$
& \cellcolor{blue!8} Severe SPL $\uparrow$ \\
\midrule

w/o ACLD
& 13.01
& 4.80
& 54.9
& 46.5
& 51.2
& 42.3 \\

w/o prospective imagination
& 13.36
& 4.64
& 56.7
& 47.7
& 52.7
& 43.0 \\

w/o transition-aware gate
& 12.58
& 4.64
& 56.5
& 47.9
& 53.6
& 44.6 \\

\rowcolor{black!4}
\textbf{Full \sysname{}}
& \textbf{12.74}
& \textbf{4.57}
& \textbf{57.6}
& \textbf{48.5}
& \textbf{54.9}
& \textbf{45.5} \\

\bottomrule
\end{tabular}}
\caption{
Ablation study of the principal components of \sysname{} on R2R-CE
\texttt{val\_unseen} under the seven-height evaluation protocol.
ACLD denotes the Action-Conditioned Latent Dynamics model.
TL, NE, Avg.\ SR, and Avg.\ SPL are averaged across all seven heights;
Severe SR and SPL are averaged over the four large offsets satisfying
$|\delta h|\geq0.50$~m.
}
\label{tab:ablation}
\end{table}

We further ablate the principal designs of \sysname{} in \cref{tab:ablation}.
\emph{w/o ACLD} removes the dynamics predictor and V-JEPA features, and directly copies the original node features into the subsequent world-state interface.
\emph{w/o prospective imagination} keeps cross-height alignment for observed states but disables imagination for prospective (unvisited) states.
\emph{w/o transition-aware gate} replaces the learned difficulty gate with direct residual fusion of the constructed world state.
As shown in \cref{tab:ablation}, all three designs contribute, with ACLD mattering most.
Removing ACLD drops Avg.\ SR/SPL to 54.9/46.5 and Severe SR/SPL to 51.2/42.3.
Disabling prospective imagination yields a milder decline, with Avg.\ SR/SPL of 56.7/47.7 and Severe SR/SPL of 52.7/43.0.
This indicates that cross-height alignment on observed states already helps, while further imagining unvisited candidates improves robustness under large height shifts.
Removing the transition-aware gate also hurts, with Avg.\ SR/SPL of 56.5/47.9 and Severe SR/SPL of 53.6/44.6.
This shows that adaptively weighting imagined evidence according to prediction difficulty is more effective than always fusing the constructed world state.

\subsection{Cross-Benchmark Evaluation}
\label{subsec:cross_benchmark_evaluation}

\begin{table}[t]
\centering
\small
\setlength{\tabcolsep}{2.2pt}
\resizebox{\columnwidth}{!}{\begin{tabular}{l|lcccccc}
\toprule
Benchmark
& Method
& \cellcolor{red!10} TL $\downarrow$
& \cellcolor{red!10} NE $\downarrow$
& \cellcolor{red!10} FR $\downarrow$
& \cellcolor{red!10} StR $\downarrow$
& \cellcolor{black!8} SR $\uparrow$
& \cellcolor{black!8} SPL $\uparrow$ \\
\midrule

\multirow{3}{*}{VLN-PE}
& RDP~\cite{vlnpe}
& \textbf{12.70}
& 6.72
& \textbf{24.6}
& 3.1
& 25.2
& 17.7 \\
& ETP-R1
& 13.48
& 6.20
& 25.5
& \textbf{3.0}
& 28.5
& 20.8 \\
& \sysname{}
& 13.02
& \textbf{5.97}
& 24.8
& \textbf{3.0}
& \textbf{31.3}
& \textbf{23.1} \\

\midrule

\multirow{3}{*}{VLNVerse}
& RDP~\cite{vlnpe}
& \textbf{9.14}
& 3.69
& \textbf{0.4}
& \textbf{0.0}
& \textbf{51.8}
& \textbf{45.0} \\
& ETP-R1
& 11.26
& 2.98
& 20.9
& 1.3
& 48.9
& 34.0 \\
& \sysname{}
& 11.06
& \textbf{2.92}
& 20.8
& 1.4
& 50.3
& 35.9 \\

\bottomrule
\end{tabular}}
\caption{
Cross-benchmark evaluation on the \texttt{val\_unseen} splits of
VLN-PE and VLNVerse.
ETP-R1 and \sysname{} are trained on R2R-CE and evaluated zero-shot.
RDP~\cite{vlnpe} is trained on the corresponding target benchmark and serves as an in-domain baseline.
}
\label{tab:cross_benchmark_zeroshot}
\end{table}

We further evaluate \sysname{} beyond R2R-CE.
Specifically, we directly transfer models trained on R2R-CE to VLN-PE~\cite{vlnpe} and VLNVerse~\cite{vlnverse} without any target-domain fine-tuning, using the Unitree H1 (Physical) embodiment (nominal camera height ${\approx}1.77$~m).
This setting jointly introduces changes in the simulation platform, visual observations, and embodiment configurations, together with a large upward camera-height shift relative to the default height $h_0{=}1.25$~m.
It therefore provides a stringent test of whether the learned world representation generalizes beyond the training benchmark.
On both benchmarks, we additionally report RDP~\cite{vlnpe}, a continuous-control baseline trained on the corresponding target benchmark, as an in-domain reference.
We note that RDP is not a state-of-the-art specialist on these platforms, but it is a reasonably strong baseline and thus a fair point of comparison.
As shown in \cref{tab:cross_benchmark_zeroshot}, zero-shot \sysname{} outperforms ETP-R1 on both benchmarks.
On VLN-PE, SR/SPL rise from 28.5/20.8 to 31.3/23.1, while also exceeding the reported RDP result on SR and SPL.
On VLNVerse, SR/SPL also improve from 48.9/34.0 to 50.3/35.9 and become comparable to in-domain RDP on success rate.
The remaining gap is mainly attributable to the lack of physics-oriented control training: fall rate and stuck rate remain substantially worse than RDP and drag down overall navigation performance.
Overall, \sysname{} consistently improves transfer performance over ETP-R1 under the joint platform, visual-domain, embodiment, and camera-height shifts.

\subsection{Real-World Experiments}
\label{subsec:real_world}

\begin{figure}[t]
    \centering
    \includegraphics[width=\columnwidth]{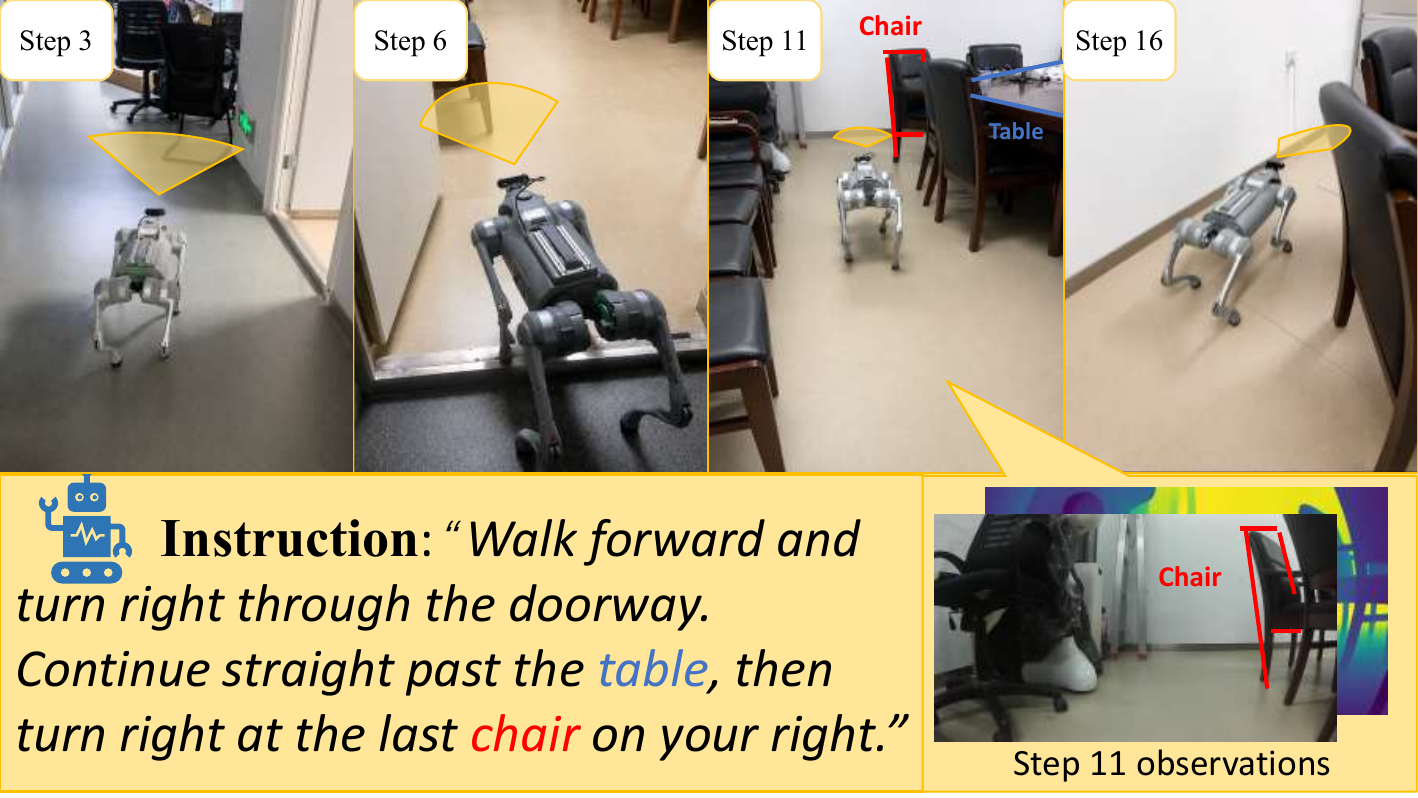}
    \caption{
    Real-world deployment on a Unitree Go2 with an Intel RealSense D435i RGB-D camera (optical center $\approx$0.42\,m).
    The low viewpoint can prevent whole-object observation (e.g., the table at step~11), illustrating a severe cross-height transfer setting beyond simulation.
    }
    \label{fig:real_world}
\end{figure}

We further deploy the monocular navigation model MonoVLN~\cite{monovln} and \sysname{} (MonoVLN) on a Unitree Go2 quadruped equipped with an Intel RealSense D435i RGB-D camera, to assess transfer beyond simulation.
The optical center of the camera is approximately $0.42$\,m above the ground, inducing a more severe downward height shift than any of our simulation settings.
As shown in \cref{fig:real_world}, the quadruped's low viewpoint often prevents a complete observation of even simple objects during navigation (e.g., the table at step~11), which can lead to incorrect scene understanding and makes the setting particularly challenging.
This further underscores the practical importance of the camera-height shift problem studied in this paper for real-robot deployment.
We evaluate on 60 matched trials.
\sysname{} (MonoVLN) improves the strict success rate from $5/60$ ($8.3\%$) to $9/60$ ($15.0\%$), and the combined success and partial-success rate from $12/60$ ($20.0\%$) to $21/60$ ($35.0\%$).
Detailed deployment and evaluation protocols are provided in the supplementary material.

\section{Conclusion}

We studied camera-height variation as an important yet underexplored source of embodiment shift in Vision-and-Language Navigation.
We proposed \textbf{Height-Aware World Modeling} (\sysname), which formulates camera-height variation as a vertical embodied action and comprises an action-conditioned latent dynamics model and observed--imagined world-state construction.
Through in-domain experiments on R2R-CE, zero-shot cross-domain evaluations on VLN-PE and VLNVerse under dynamics differences, and real-robot deployment under a sim-to-real gap, we demonstrate the importance of camera-height variation for embodied navigation and verify the effectiveness of \sysname{}.

\section*{Acknowledgments}
This work was supported in part by the National Natural Science Foundation of China under Grants 62472422, U25A20536, U23A20387, 62236008, 62606043, U2333215.

\bibliography{main}

\clearpage
\setcounter{secnumdepth}{1} \setcounter{page}{1} \setcounter{section}{0} \setcounter{figure}{0} \setcounter{table}{0} \setcounter{equation}{0} \renewcommand{\thesection}{\Alph{section}.} \renewcommand{\thefigure}{H\arabic{figure}} \renewcommand{\thetable}{H\arabic{table}} \renewcommand{\theequation}{H\arabic{equation}}
\newcommand{\suppcontentsitem}[2]{  \noindent{\Large\ref{#1}~#2}\dotfill{\Large\pageref{#1}}\par
}
\newcommand{\supptitlecontents}{  \begin{minipage}[t][0.88\textheight][s]{\textwidth}
    \begin{center}
      {\LARGE\bfseries Supplementary Material\par}
      \vspace{0.55em}
      {\Large\bfseries
      Height-Aware World Modeling for Continuous Vision-and-Language Navigation\par}
    \end{center}
    \vspace{1.6em}
    {\centering\Large\bfseries Contents\par}
    \vspace{0.4em}
    \vfill
    \suppcontentsitem{sec:sup_height_sensitivity}{Per-Height Evaluation of Existing Methods}
    \vfill
    \suppcontentsitem{sec:supp_wm_pretraining}{Dynamics Pretraining Details}
    \vfill
    \suppcontentsitem{sec:supp_training_overhead}{Training Optimization Overhead}
    \vfill
    \suppcontentsitem{sec:supp_wm_predictor_quality}{Dynamics Predictor Quality Analysis}
    \vfill
    \suppcontentsitem{sec:supp_hawm_height_results}{Detailed Seven-Height Results of \sysname{}}
    \vfill
    \suppcontentsitem{sec:supp_additional_ablations}{Additional Ablation Studies}
    \vfill
    \suppcontentsitem{sec:supp_visualization}{Qualitative Visualizations}
    \vfill
    \suppcontentsitem{sec:supp_real_world}{Real-World Deployment Protocol}
    \vfill
  \end{minipage}}

\ifSubfilesClassLoaded{        \supptitlecontents
    \clearpage
        \setcounter{page}{1}
}{        \clearpage
    \twocolumn[
        \supptitlecontents
    ]
    \clearpage
        \setcounter{page}{1}
}

\section{Per-Height Evaluation of Existing Methods}
\label{sec:sup_height_sensitivity}

This section provides the complete per-height results of existing VLN-CE methods under the seven-height evaluation protocol described in the main paper.
Table~1 in the main paper summarizes the performance of the evaluated baselines at the default height and across all seven heights, while the following tables report their complete results on the R2R-CE \texttt{val\_unseen} split.

\begin{table}[h]
\centering
\small
\setlength{\tabcolsep}{2.6pt}
\renewcommand{\arraystretch}{0.95}
\resizebox{\columnwidth}{!}{\begin{tabular}{c|ccccccc}
\toprule
$\delta h$ (m)
& \cellcolor{red!10} TL $\downarrow$
& \cellcolor{red!10} NE $\downarrow$
& \cellcolor{black!8} OSR $\uparrow$
& \cellcolor{black!8} SR $\uparrow$
& \cellcolor{black!8} SPL $\uparrow$
& \cellcolor{black!8} SDTW $\uparrow$
& \cellcolor{black!8} NDTW $\uparrow$ \\
\midrule
$-0.75$ & 17.92 & 6.06 & 55.8 & 42.6 & 32.4 & 31.3 & 46.9 \\
$-0.50$ & 17.18 & 5.65 & 59.2 & 47.3 & 36.6 & 35.1 & 49.9 \\
$-0.25$ & 18.60 & 5.91 & 56.3 & 45.5 & 34.2 & 33.3 & 47.4 \\
$+0.00$ & 18.83 & 5.89 & 58.8 & 47.3 & 35.9 & 34.6 & 47.9 \\
$+0.25$ & 19.34 & 5.92 & 57.3 & 45.1 & 33.3 & 32.5 & 47.3 \\
$+0.50$ & 18.44 & 5.93 & 54.9 & 43.4 & 31.4 & 30.8 & 46.2 \\
$+0.75$ & 19.56 & 6.21 & 51.2 & 40.3 & 29.3 & 28.4 & 44.4 \\
\midrule
Mean    & 18.55 & 5.94 & 56.2 & 44.5 & 33.3 & 32.3 & 47.2 \\
\bottomrule
\end{tabular}}
\caption{Per-height evaluation of g3D-LF on the R2R-CE \texttt{val\_unseen} split.}
\label{tab:sup_g3d_height}
\end{table}

\begin{table}[h]
\centering
\small
\setlength{\tabcolsep}{2.6pt}
\renewcommand{\arraystretch}{0.95}
\resizebox{\columnwidth}{!}{\begin{tabular}{c|ccccccc}
\toprule
$\delta h$ (m)
& \cellcolor{red!10} TL $\downarrow$
& \cellcolor{red!10} NE $\downarrow$
& \cellcolor{black!8} OSR $\uparrow$
& \cellcolor{black!8} SR $\uparrow$
& \cellcolor{black!8} SPL $\uparrow$
& \cellcolor{black!8} SDTW $\uparrow$
& \cellcolor{black!8} NDTW $\uparrow$ \\
\midrule
$-0.75$ & 16.16 & 5.41 & 59.0 & 46.7 & 35.6 & 34.8 & 50.8 \\
$-0.50$ & 14.69 & 4.91 & 60.6 & 51.6 & 41.1 & 40.1 & 55.4 \\
$-0.25$ & 14.63 & 4.74 & 62.0 & 54.8 & 43.6 & 42.3 & 56.5 \\
$+0.00$ & 14.09 & 4.53 & 63.6 & 55.8 & 44.8 & 43.4 & 58.2 \\
$+0.25$ & 14.08 & 4.70 & 61.6 & 52.7 & 42.5 & 40.2 & 56.3 \\
$+0.50$ & 14.08 & 5.22 & 56.7 & 46.8 & 36.9 & 35.3 & 53.3 \\
$+0.75$ & 15.12 & 5.84 & 49.9 & 39.4 & 30.6 & 29.2 & 48.6 \\
\midrule
Mean    & 14.69 & 5.05 & 59.0 & 49.7 & 39.3 & 37.9 & 54.1 \\
\bottomrule
\end{tabular}}
\caption{Per-height evaluation of MonoVLN~\cite{monovln} on the R2R-CE \texttt{val\_unseen} split.}
\label{tab:sup_monovln_height}
\end{table}

\begin{table}[h]
\centering
\small
\setlength{\tabcolsep}{2.6pt}
\renewcommand{\arraystretch}{0.95}
\resizebox{\columnwidth}{!}{\begin{tabular}{c|ccccccc}
\toprule
$\delta h$ (m)
& \cellcolor{red!10} TL $\downarrow$
& \cellcolor{red!10} NE $\downarrow$
& \cellcolor{black!8} OSR $\uparrow$
& \cellcolor{black!8} SR $\uparrow$
& \cellcolor{black!8} SPL $\uparrow$
& \cellcolor{black!8} SDTW $\uparrow$
& \cellcolor{black!8} NDTW $\uparrow$ \\
\midrule
$-0.75$ & 21.79 & 5.76 & 58.1 & 47.0 & 32.4 & 32.2 & 43.9 \\
$-0.50$ & 17.10 & 4.89 & 67.5 & 57.3 & 43.1 & 42.2 & 54.0 \\
$-0.25$ & 14.76 & 4.75 & 67.6 & 58.6 & 47.0 & 45.3 & 58.0 \\
$+0.00$ & 13.28 & 4.63 & 67.1 & 59.2 & 49.1 & 47.0 & 60.6 \\
$+0.25$ & 12.05 & 4.72 & 62.2 & 54.8 & 46.8 & 44.5 & 61.3 \\
$+0.50$ & 11.20 & 5.05 & 57.5 & 50.7 & 44.0 & 41.2 & 60.3 \\
$+0.75$ & 11.14 & 5.43 & 49.2 & 43.4 & 37.5 & 35.2 & 56.9 \\
\midrule
Mean    & 14.47 & 5.03 & 61.3 & 53.0 & 42.8 & 41.1 & 56.4 \\
\bottomrule
\end{tabular}}
\caption{Per-height evaluation of BEV-BERT on the R2R-CE \texttt{val\_unseen} split.}
\label{tab:sup_bevbert_height}
\end{table}

\begin{table}[h]
\centering
\small
\setlength{\tabcolsep}{2.6pt}
\renewcommand{\arraystretch}{0.95}
\resizebox{\columnwidth}{!}{\begin{tabular}{c|ccccccc}
\toprule
$\delta h$ (m)
& \cellcolor{red!10} TL $\downarrow$
& \cellcolor{red!10} NE $\downarrow$
& \cellcolor{black!8} OSR $\uparrow$
& \cellcolor{black!8} SR $\uparrow$
& \cellcolor{black!8} SPL $\uparrow$
& \cellcolor{black!8} SDTW $\uparrow$
& \cellcolor{black!8} NDTW $\uparrow$ \\
\midrule
$-0.75$ & 16.94 & 5.89 & 53.9 & 45.4 & 31.9 & 33.0 & 46.5 \\
$-0.50$ & 14.96 & 5.06 & 63.8 & 56.0 & 43.6 & 43.8 & 56.4 \\
$-0.25$ & 13.00 & 4.59 & 67.7 & 60.4 & 50.4 & 49.2 & 61.9 \\
$+0.00$ & 11.75 & 4.19 & 68.0 & 63.1 & 54.4 & 52.5 & 65.6 \\
$+0.25$ & 11.26 & 4.17 & 65.7 & 60.0 & 52.4 & 50.8 & 66.1 \\
$+0.50$ & 10.93 & 4.52 & 61.6 & 55.4 & 48.8 & 47.2 & 64.0 \\
$+0.75$ & 11.58 & 5.09 & 56.1 & 50.1 & 42.9 & 41.6 & 59.4 \\
\midrule
Mean    & 12.92 & 4.79 & 62.4 & 55.8 & 46.3 & 45.4 & 60.0 \\
\bottomrule
\end{tabular}}
\caption{Per-height evaluation of ETP-R1 on the R2R-CE \texttt{val\_unseen} split.}
\label{tab:sup_etpr1_height}
\end{table}

\begin{table}[h]
\centering
\small
\setlength{\tabcolsep}{2.6pt}
\renewcommand{\arraystretch}{0.95}
\resizebox{\columnwidth}{!}{\begin{tabular}{c|ccccccc}
\toprule
$\delta h$ (m)
& \cellcolor{red!10} TL $\downarrow$
& \cellcolor{red!10} NE $\downarrow$
& \cellcolor{black!8} OSR $\uparrow$
& \cellcolor{black!8} SR $\uparrow$
& \cellcolor{black!8} SPL $\uparrow$
& \cellcolor{black!8} SDTW $\uparrow$
& \cellcolor{black!8} NDTW $\uparrow$ \\
\midrule
$-0.75$ & 9.67 & 4.96 & 53.2 & 46.8 & 41.1 & 40.2 & 62.0 \\
$-0.50$ & 9.18 & 5.02 & 50.5 & 45.7 & 40.4 & 39.3 & 61.8 \\
$-0.25$ & 9.56 & 4.88 & 57.4 & 51.7 & 47.1 & 45.1 & 64.8 \\
$+0.00$ & 9.29 & 5.15 & 57.2 & 52.3 & 48.2 & 45.8 & 64.5 \\
$+0.25$ & 9.21 & 5.32 & 56.0 & 50.8 & 47.0 & 44.5 & 63.3 \\
$+0.50$ & 9.23 & 5.29 & 54.8 & 49.8 & 46.2 & 43.5 & 62.8 \\
$+0.75$ & 9.30 & 5.60 & 52.3 & 45.6 & 42.4 & 39.6 & 60.8 \\
\midrule
Mean    & 9.35 & 5.17 & 54.5 & 49.0 & 44.6 & 42.6 & 62.9 \\
\bottomrule
\end{tabular}}
\caption{Per-height evaluation of Uni-NaVid on the R2R-CE \texttt{val\_unseen} split.}
\label{tab:sup_uninavid_height}
\end{table}

\begin{table}[h]
\centering
\small
\setlength{\tabcolsep}{2.6pt}
\renewcommand{\arraystretch}{0.95}
\resizebox{\columnwidth}{!}{\begin{tabular}{c|ccccccc}
\toprule
$\delta h$ (m)
& \cellcolor{red!10} TL $\downarrow$
& \cellcolor{red!10} NE $\downarrow$
& \cellcolor{black!8} OSR $\uparrow$
& \cellcolor{black!8} SR $\uparrow$
& \cellcolor{black!8} SPL $\uparrow$
& \cellcolor{black!8} SDTW $\uparrow$
& \cellcolor{black!8} NDTW $\uparrow$ \\
\midrule
$-0.75$ & 10.94 & 5.41 & 60.8 & 52.1 & 45.1 & 43.8 & 60.5 \\
$-0.50$ & 10.13 & 4.80 & 65.3 & 58.1 & 51.5 & 50.0 & 65.3 \\
$-0.25$ & 10.47 & 4.53 & 68.1 & 60.8 & 54.3 & 52.3 & 66.1 \\
$+0.00$ & 10.60 & 4.50 & 68.0 & 60.6 & 54.0 & 52.3 & 66.2 \\
$+0.25$ & 10.82 & 4.60 & 67.7 & 58.1 & 51.3 & 49.5 & 64.7 \\
$+0.50$ & 11.38 & 5.17 & 64.0 & 52.5 & 45.9 & 44.1 & 60.6 \\
$+0.75$ & 14.68 & 6.40 & 57.2 & 40.4 & 32.7 & 31.6 & 48.4 \\
\midrule
Mean    & 11.29 & 5.06 & 64.4 & 54.7 & 47.8 & 46.2 & 61.7 \\
\bottomrule
\end{tabular}}
\caption{Per-height evaluation of NaVIDA on the R2R-CE \texttt{val\_unseen} split.}
\label{tab:sup_navida_height}
\end{table}

\begin{table}[h]
\centering
\small
\setlength{\tabcolsep}{2.6pt}
\renewcommand{\arraystretch}{0.95}
\resizebox{\columnwidth}{!}{\begin{tabular}{c|ccccccc}
\toprule
$\delta h$ (m)
& \cellcolor{red!10} TL $\downarrow$
& \cellcolor{red!10} NE $\downarrow$
& \cellcolor{black!8} OSR $\uparrow$
& \cellcolor{black!8} SR $\uparrow$
& \cellcolor{black!8} SPL $\uparrow$
& \cellcolor{black!8} SDTW $\uparrow$
& \cellcolor{black!8} NDTW $\uparrow$ \\
\midrule
$-0.75$ & 10.24 & 5.02 & 62.8 & 57.4 & 52.9 & 49.4 & 64.2 \\
$-0.50$ &  9.82 & 4.90 & 62.6 & 58.0 & 53.9 & 50.3 & 65.8 \\
$-0.25$ &  9.67 & 4.82 & 64.6 & 59.9 & 55.9 & 51.7 & 66.5 \\
$+0.00$ &  9.87 & 4.91 & 63.2 & 58.6 & 54.8 & 50.6 & 65.4 \\
$+0.25$ &  9.63 & 4.85 & 64.1 & 58.9 & 54.4 & 50.7 & 66.0 \\
$+0.50$ & 10.17 & 5.36 & 59.9 & 52.4 & 47.7 & 44.2 & 61.1 \\
$+0.75$ & 10.96 & 5.86 & 53.4 & 44.3 & 39.5 & 36.9 & 55.9 \\
\midrule
Mean    & 10.05 & 5.10 & 61.5 & 55.6 & 51.3 & 47.7 & 63.6 \\
\bottomrule
\end{tabular}}
\caption{Per-height evaluation of JanusVLN on the R2R-CE \texttt{val\_unseen} split.}
\label{tab:sup_janusvln_height}
\end{table}

\clearpage

\section{Dynamics Pretraining Details}
\label{sec:supp_wm_pretraining}

This section describes the pretraining of the action-conditioned latent dynamics model in \sysname{}, including simulator data generation, transition sampling, latent extraction, architecture, and optimization.
The dynamics model is trained independently of the navigation policy as the predictive core of height-aware world modeling.
It learns a one-step action-conditioned transition in the dense feature space of the frozen visual encoder introduced in the main paper.
Its concrete instantiation is specified below.

\subsection{Simulator Data Generation}

\paragraph{Scenes and camera configuration.}
We generate training pairs in Habitat~\cite{habitat} from Matterport3D (MP3D)
reconstructions~\cite{mp3d}.  Samples are drawn over the navigable mesh
without using navigation instructions or expert trajectories.
Dynamics pretraining uses only training scenes and excludes all R2R-CE
\texttt{val\_seen}, \texttt{val\_unseen}, and \texttt{test} scenes used for
downstream evaluation.

Both source and target images are rendered at $384\times384$ resolution with a
$90^\circ$ horizontal field of view.  For each candidate transition, we sample a
random navigable source point and a yaw uniformly from $[-\pi,\pi)$.  Points on
small disconnected navmesh islands (island radius below 1\,m) are rejected.  A
forward transition is executed with Habitat's no-sliding pathfinder operation
and is retained only when the realized endpoint is within 5\,cm of the intended
endpoint.  This removes transitions blocked by walls or other geometry.  We
also cast an upward ray at both endpoints and require at least 10\,cm of
clearance between the camera and the ceiling.  The accepted source--target
images are JPEG-compressed at quality 92 and stored, together with their
transition indices and pose metadata, in an LMDB database.

\subsection{Transition Sampling}

\paragraph{Discrete transition space.}
The complete discretization is given in \cref{tab:supp_wm_action_space}.  Camera
height is represented by seven absolute values centered at the standard
R2R-CE camera height of 1.25\,m.  The corresponding height-change vocabulary
contains 13 bins and covers every valid difference between two grid heights.

\paragraph{Balanced axis composition.}
The three movable axes are forward motion, yaw rotation, and height change,
denoted by $\{\rho,\Delta\psi,\Delta h\}$.  Sampling each axis independently
would overproduce compound transitions and underrepresent primitive motions.
We therefore sample the active subset first.  Single-axis, double-axis, and
triple-axis transitions receive total probabilities 0.45, 0.35, and 0.20,
respectively.

\begin{table}[h]
    \centering
    \small
    \setlength{\tabcolsep}{3pt}
    \renewcommand{\arraystretch}{1.05}
    \begin{tabular}{@{}lcc@{}}
        \toprule
        Variable & Values & Bins \\
        \midrule
        Forward distance $\rho$ (m)
            & $\{0,0.25,0.50\}$ & 3 \\
        Yaw change $\Delta\psi$ ($^\circ$)
            & $\{-30,-15,0,15,30\}$ & 5 \\
        Camera height $h$ (m)
            & $\{0.50,0.75,\ldots,2.00\}$ & 7 \\
        Height change $\Delta h$ (m)
            & $\{-1.50,-1.25,\ldots,1.50\}$ & 13 \\
        \bottomrule
    \end{tabular}
\caption{Discrete transition space used for dynamics pretraining.}
\label{tab:supp_wm_action_space}
\end{table}

\paragraph{Curriculum sampling.}
During optimization, we further order the sampled transitions by difficulty.
For transition $i$, let $n_i$ be the number of active axes and define
\begin{equation}
    m_i = \max\left(
        \frac{|\rho_i|}{0.5},
        \frac{|\Delta\psi_i|}{30^\circ},
        \frac{|\Delta h_i|}{1.5}
    \right).
\end{equation}
At epoch $e$, out of $E=60$ epochs, we set
\begin{equation}
\begin{aligned}
q_e
&=
\min\left(1,\frac{e-1}{0.5E}\right), \\
n_{\max}(e)
&=
1+\operatorname{round}(2q_e), \\
m_{\max}(e)
&=
0.4+0.6q_e .
\end{aligned}
\label{eq:supp_wm_curriculum}
\end{equation}
Only samples satisfying $n_i\le n_{\max}(e)$ and
$m_i\le m_{\max}(e)$ are used at epoch $e$.  Training therefore begins with
small single-axis changes and reaches the full three-axis transition space by
the midpoint of training.

\subsection{Architecture of the Latent Dynamics Model}

We instantiate the frozen visual encoder $\Phi_{\mathrm{vis}}$ introduced in
the main paper with a V-JEPA~2.1 ViT-B/16 encoder~\cite{vjepa2_1}. It maps each
$384\times384$ observation to a $24\times24$ grid of 576 patch tokens, each
with dimension 768. A static
image is repeated over the encoder's two-frame tubelet dimension, and the EMA
encoder weights are used throughout.  Only the action-conditioned Transformer
predictor of the dynamics model is optimized.  Its source patch tokens are projected from 768 to a
512-dimensional predictor space.  The transition is represented by two
conditioning tokens:
\begin{equation}
\begin{aligned}
    \boldsymbol{c}_{\mathrm{act}}
        &= \boldsymbol{e}_\rho(\rho)
        +\boldsymbol{e}_\psi(\Delta\psi)
        +\boldsymbol{e}_h(\Delta h),\\
    \boldsymbol{c}_{\mathrm{state}}
        &= \boldsymbol{e}_s(h_s).
\end{aligned}
\end{equation}
Here $\boldsymbol{e}_\rho$, $\boldsymbol{e}_\psi$,
$\boldsymbol{e}_h$, and $\boldsymbol{e}_s$ are learnable embeddings for
forward displacement, yaw change, height change, and source height,
respectively.
The target height is not separately embedded in the final model because it is
already determined by $h_s+\Delta h$.  The two conditioning tokens are prepended
to the 576 projected patch tokens.  The resulting sequence is processed by six
non-causal Transformer blocks with width 512, eight attention heads, an MLP
ratio of 4, and two-dimensional rotary positional embeddings over the
$24\times24$ patch grid.  After removing the conditioning tokens, a LayerNorm
and linear projection map the sequence back to 768 dimensions.  The projected
output is interpreted as a residual $\Delta\boldsymbol{Z}_\theta$ and added to
the source latent,
$\widehat{\boldsymbol{Z}}_t=\boldsymbol{Z}_s+\Delta\boldsymbol{Z}_\theta$.
Linear layers and embedding tables
are initialized with a truncated normal distribution of standard deviation
0.02.

\subsection{Optimization}

The dynamics model is trained with a single dense latent regression objective,
\begin{equation}
    \mathcal{L}_{\mathrm{WM}}
    = \frac{1}{B N_z d_z}
      \sum_{\beta=1}^{B}\sum_{n=1}^{N_z}\sum_{d=1}^{d_z}
      \left(
      [\widehat{\boldsymbol{Z}}_t]_{\beta n d}
      -
      [\boldsymbol{Z}_t]_{\beta n d}
      \right)^2,
    \label{eq:supp_wm_loss}
\end{equation}
where $\beta$ indexes samples in a batch of size $B$, $N_z=576$ is the token
count, and $d_z=768$ is the latent dimension.

We optimize all dynamics-model parameters with AdamW for 60 epochs using a batch size
of 64, a peak learning rate of $3\times10^{-4}$, and weight decay 0.05.  The
learning rate increases linearly during the first 5\% of the planned
updates and then follows cosine decay toward 5\% of the peak learning rate.

\section{Training Optimization Overhead}
\label{sec:supp_training_overhead}

\sysname{} adopts a decoupled two-stage training procedure.
During latent-dynamics pretraining, the V-JEPA encoder remains frozen and only the $19.7$M-parameter ACLD predictor is optimized.
During downstream navigation training, V-JEPA and ACLD are frozen, while the WorldGraphAdapter adds $8.8$M trainable parameters to ETP-R1.
This increases the downstream trainable parameter count from $373.2$M to $382.0$M ($+2.4\%$), with the full ETP-R1 VLN transformer and the adapter jointly optimized.
To summarize the gradient-based optimization scale across the two stages, we compute the parameter-update volume
\begin{equation}
V_{\mathrm{opt}}
=
\sum_{s}
N_{s}^{\mathrm{trainable}}\,T_{s},
\end{equation}
by summing, over each training stage $s$, the product of the trainable parameter count $N_{s}^{\mathrm{trainable}}$ and the number of optimizer updates $T_{s}$.
The complete \sysname{} pipeline has a parameter-update volume of $2.351$T, approximately $1.05\times$ that of height-augmented training (HtAug; $2.239$T).
Moreover, the pretrained dynamics model is independent of the downstream navigation policy and can be reused across navigation backbones.
On MonoVLN, adding \sysname{} increases per-step inference latency from 30\,ms to 88\,ms.

\begin{table}[t]
\centering
\small
\setlength{\tabcolsep}{2.5pt}
\renewcommand{\arraystretch}{1.05}
\resizebox{\columnwidth}{!}{\begin{tabular}{lcccc}
\toprule
Method
& WM Trainable
& Nav.\ Trainable
& Added Nav.\ Params
& Opt.\ Volume \\
\midrule
ETP-R1 + HtAug
& --
& $373.160$M
& --
& $2.239$T ($1.00\times$) \\
\sysname{} (ETP-R1)
& $19.721$M
& $381.962$M
& $+8.803$M ($+2.359\%$)
& $2.351$T ($1.05\times$) \\
\bottomrule
\end{tabular}}
\caption{
Training optimization overhead of \sysname{} relative to HtAug on ETP-R1.
The V-JEPA encoder and ACLD predictor are frozen during downstream navigation training; ACLD is optimized only in dynamics pretraining.
\sysname{} values include both dynamics pretraining and downstream navigation training.
Parameter-update volume is the sum over training stages of trainable parameter count $\times$ optimizer updates.
}
\label{tab:supp_training_overhead}
\end{table}

\section{Dynamics Predictor Quality Analysis}
\label{sec:supp_wm_predictor_quality}

To verify that the action-conditioned latent dynamics model $D_{\theta}$ learns
conditioned transitions, we compare the learned predictor against an
identity baseline $\widehat{\boldsymbol{Z}}_t=\boldsymbol{Z}_s$ in the frozen
encoder latent space.
We report mean-squared error (MSE; lower is better) and cosine similarity
(higher is better) between the predicted and ground-truth target latents.
Unless noted otherwise, metrics are computed on held-out transition pairs
rendered in scenes unused during dynamics pretraining.

\begin{table}[t]
\centering
\small
\setlength{\tabcolsep}{3.0pt}
\renewcommand{\arraystretch}{1.05}
\resizebox{\columnwidth}{!}{\begin{tabular}{lccccc}
\toprule
Transition type
& $N$
& MSE $\downarrow$
& Identity MSE
& Cosine $\uparrow$
& Identity Cosine \\
\midrule
All (held-out)
& 5500
& 0.227
& 0.595
& 0.901
& 0.754 \\
Height-only
& 1239
& 0.210
& 0.529
& 0.909
& 0.781 \\
Navigation-only
& 2033
& 0.210
& 0.574
& 0.909
& 0.763 \\
Joint
& 2228
& 0.252
& 0.652
& 0.890
& 0.731 \\
\bottomrule
\end{tabular}}
\caption{
Latent prediction quality of the learned dynamics model versus an identity
baseline.
All rows use the same held-out protocol on R2R-CE \texttt{val\_unseen} scenes
(near expert paths; balanced mixture of height-only, navigation-only, and joint
transitions with nonzero planar motion and nonzero $\Delta h$).
}
\label{tab:supp_wm_predictor_quality}
\end{table}

As shown in \cref{tab:supp_wm_predictor_quality}, the learned predictor
substantially outperforms the identity baseline on every transition type:
overall MSE drops from 0.595 to 0.227 and cosine similarity rises from 0.754
to 0.901.
The gains hold for both height-only and navigation-only transitions, and remain
clear for joint planar--vertical transitions.

\begin{table}[t]
\centering
\small
\setlength{\tabcolsep}{2.8pt}
\renewcommand{\arraystretch}{1.05}
\resizebox{\columnwidth}{!}{\begin{tabular}{llcccc}
\toprule
Axis
& Value
& MSE $\downarrow$
& Identity MSE
& Cosine $\uparrow$
& Identity Cosine \\
\midrule
$|\Delta h|$ (m)
& 0.25
& 0.210
& 0.563
& 0.909
& 0.767 \\
& 0.50
& 0.237
& 0.614
& 0.897
& 0.746 \\
& 0.75
& 0.264
& 0.649
& 0.884
& 0.732 \\
& 1.00
& 0.282
& 0.669
& 0.876
& 0.724 \\
& 1.50
& 0.324
& 0.709
& 0.856
& 0.707 \\
\midrule
$\rho$ (m)
& 0.00
& 0.223
& 0.594
& 0.903
& 0.754 \\
& 0.25
& 0.225
& 0.581
& 0.902
& 0.760 \\
& 0.50
& 0.238
& 0.614
& 0.896
& 0.746 \\
\midrule
$|\Delta\psi|$ ($^\circ$)
& 0
& 0.208
& 0.518
& 0.910
& 0.786 \\
& 15
& 0.222
& 0.625
& 0.903
& 0.742 \\
& 30
& 0.261
& 0.685
& 0.886
& 0.717 \\
\bottomrule
\end{tabular}}
\caption{
Prediction error versus transition magnitude on the same held-out
\texttt{val\_unseen} set as \cref{tab:supp_wm_predictor_quality}.
For yaw, $\pm15^\circ$ and $\pm30^\circ$ are averaged by absolute value.
The learned predictor remains better than identity across all bins, with
larger motions becoming harder as expected.
}
\label{tab:supp_wm_predictor_by_magnitude}
\end{table}

\Cref{tab:supp_wm_predictor_by_magnitude} further breaks down error by
$|\Delta h|$, forward distance $\rho$, and absolute yaw change $|\Delta\psi|$.
Prediction quality degrades gracefully as $|\Delta h|$ increases, while the
learned predictor consistently remains well above the identity baseline.

\paragraph{Condition sensitivity.}
We further test whether the predictor uses the supplied transition conditions on the held-out joint subset ($N{=}2228$; nonzero planar motion and nonzero $\Delta h$).
Keeping source and target latents fixed, we replace the condition tokens by within-batch permutations of height-related conditions, planar-action conditions, or all conditions together (five permutations averaged), and compare against the correctly conditioned prediction.
As shown in \cref{tab:supp_wm_condition_sensitivity}, correct conditioning attains the lowest error (MSE $0.252$, cosine $0.890$), while height shuffling, planar-action shuffling, and full shuffling raise MSE to $0.387$, $0.433$, and $0.477$, respectively.
On a per-sample basis, the correctly conditioned MSE is lower than the planar-shuffled, height-shuffled, and fully shuffled MSE on $100.0\%$, $99.6\%$, and $99.9\%$ of transitions.
Together with the identity comparison above, these results indicate that $D_{\theta}$ relies on both planar and height conditions to predict latent transitions.

\begin{table}[t]
\centering
\small
\setlength{\tabcolsep}{3.0pt}
\renewcommand{\arraystretch}{1.05}
\resizebox{\columnwidth}{!}{\begin{tabular}{lcc}
\toprule
Condition supplied to ACLD
& MSE $\downarrow$
& Cosine $\uparrow$ \\
\midrule
Correct condition
& $0.252$
& $0.890$ \\
Height shuffled
& $0.387$
& $0.829$ \\
Planar action shuffled
& $0.433$
& $0.808$ \\
Fully shuffled
& $0.477$
& $0.789$ \\
Identity (reference)
& $0.652$
& $0.731$ \\
\bottomrule
\end{tabular}}
\caption{
Condition sensitivity on held-out joint transitions ($N{=}2228$).
Shuffled rows average five within-batch permutations of the indicated condition subset while keeping latents fixed.
}
\label{tab:supp_wm_condition_sensitivity}
\end{table}

\section{Detailed Seven-Height Results of \sysname{}}
\label{sec:supp_hawm_height_results}

We report the detailed performance of \sysname{} at each evaluated camera
height on the R2R-CE \texttt{val\_unseen} split.
Following the seven-height evaluation protocol introduced in the main paper,
we vary only the camera height while retaining the original episode
specifications, navigation instructions, and goals.
The results are summarized in \cref{tab:hawm_per_height}; we additionally report the per-height results of the \texttt{HtAug} variant in \cref{tab:sup_htaug_height}.

\begin{table}[t]
\centering
\small
\setlength{\tabcolsep}{2.6pt}
\resizebox{\columnwidth}{!}{\begin{tabular}{cccccccc}
\toprule
$\delta h$ (m)
& \cellcolor{red!10} TL $\downarrow$
& \cellcolor{red!10} NE $\downarrow$
& \cellcolor{black!8} OSR $\uparrow$
& \cellcolor{black!8} SR $\uparrow$
& \cellcolor{black!8} SPL $\uparrow$
& \cellcolor{black!8} SDTW $\uparrow$
& \cellcolor{black!8} NDTW $\uparrow$ \\
\midrule

$-0.75$
& 16.10
& 5.21
& 55.9
& 49.9
& 37.0
& 37.2
& 51.0 \\

$-0.50$
& 13.81
& 4.59
& 64.1
& 58.9
& 47.9
& 46.8
& 59.8 \\

$-0.25$
& 12.08
& 4.32
& 65.1
& 60.7
& 52.4
& 50.1
& 64.2 \\

$\phantom{+}0.00$
& 12.83
& 4.21
& 71.6
& 63.1
& 53.4
& 51.5
& 63.7 \\

$+0.25$
& 12.07
& 4.34
& 68.6
& 59.8
& 51.9
& 50.1
& 64.7 \\

$+0.50$
& 11.45
& 4.46
& 62.9
& 57.3
& 50.0
& 47.9
& 63.8 \\

$+0.75$
& 10.83
& 4.86
& 59.4
& 53.5
& 47.0
& 45.1
& 61.9 \\

\midrule
\rowcolor{black!4}
\textbf{Mean}
& \textbf{12.74}
& \textbf{4.57}
& \textbf{63.9}
& \textbf{57.6}
& \textbf{48.5}
& \textbf{47.0}
& \textbf{61.3} \\

\bottomrule
\end{tabular}}
\caption{
Detailed performance of \sysname{} on R2R-CE \texttt{val\_unseen}
at seven relative camera-height offsets.
The mean is computed across all seven heights.
}
\label{tab:hawm_per_height}
\end{table}

\begin{table}[t]
\centering
\small
\setlength{\tabcolsep}{2.6pt}
\resizebox{\columnwidth}{!}{\begin{tabular}{cccccccc}
\toprule
$\delta h$ (m)
& \cellcolor{red!10} TL $\downarrow$
& \cellcolor{red!10} NE $\downarrow$
& \cellcolor{black!8} OSR $\uparrow$
& \cellcolor{black!8} SR $\uparrow$
& \cellcolor{black!8} SPL $\uparrow$
& \cellcolor{black!8} SDTW $\uparrow$
& \cellcolor{black!8} NDTW $\uparrow$ \\
\midrule
$-0.75$ & 25.82 & 5.42 & 59.1 & 49.1 & 32.1 & 32.5 & 42.2 \\
$-0.50$ & 20.94 & 4.67 & 67.2 & 58.1 & 41.6 & 42.1 & 52.3 \\
$-0.25$ & 18.49 & 4.37 & 69.5 & 61.6 & 46.5 & 48.0 & 57.5 \\
$\phantom{+}0.00$ & 15.69 & 4.16 & 69.0 & 62.2 & 48.9 & 51.3 & 61.7 \\
$+0.25$ & 14.52 & 4.16 & 66.8 & 59.6 & 47.8 & 50.0 & 62.6 \\
$+0.50$ & 14.15 & 4.31 & 61.8 & 56.7 & 45.1 & 47.4 & 61.4 \\
$+0.75$ & 15.44 & 5.01 & 56.1 & 48.8 & 37.8 & 39.7 & 55.0 \\
\midrule
\rowcolor{black!4}
\textbf{Mean}
& \textbf{17.86}
& \textbf{4.59}
& \textbf{64.2}
& \textbf{56.6}
& \textbf{44.4}
& \textbf{42.9}
& \textbf{56.1} \\
\bottomrule
\end{tabular}}
\caption{
Per-height evaluation of ETP-R1 with height-augmented training (\texttt{HtAug}) on the R2R-CE \texttt{val\_unseen} split.
The mean is computed across all seven heights.
}
\label{tab:sup_htaug_height}
\end{table}

Compared with the underlying ETP-R1 baseline, \sysname{} maintains more
stable navigation performance across the full range of camera-height
variations.
In particular, the per-height results complement the averaged performance
reported in the main paper and provide a more detailed view of robustness
under both lower and higher camera configurations.

\section{Additional Ablation Studies}
\label{sec:supp_additional_ablations}

We further ablate two designs under the same seven-height protocol (\cref{tab:supp_additional_ablations}).
To validate the effectiveness of unifying height change with planar navigation actions in a single dynamics model, \emph{w/o planar actions (WM pretrain)} retrains the ACLD predictor on height-only transitions ($\rho{=}0$, $\Delta\psi{=}0$) and freezes it for downstream navigation as in the full pipeline; this differs from \emph{w/o prospective imagination} in the main paper, which still uses the fully pretrained unified dynamics model but disables imagination for unvisited states at navigation time.
\emph{w/o source-type distinction} replaces the four learnable source-type embeddings---\texttt{observed}, \texttt{height\_imagined}, \texttt{future\_imagined}, and \texttt{future\_and\_height\_imagined}---with a single shared embedding, so the navigator no longer receives an explicit signal of whether each world-graph evidence item is observed or imagined.

\begin{table}[t]
\centering
\small
\setlength{\tabcolsep}{2.4pt}
\renewcommand{\arraystretch}{1.05}
\resizebox{\columnwidth}{!}{\begin{tabular}{lcccccc}
\toprule
Setting
& \cellcolor{red!10} TL $\downarrow$
& \cellcolor{red!10} NE $\downarrow$
& \cellcolor{black!8} Avg.\ SR $\uparrow$
& \cellcolor{black!8} Avg.\ SPL $\uparrow$
& \cellcolor{blue!8} Severe SR $\uparrow$
& \cellcolor{blue!8} Severe SPL $\uparrow$ \\
\midrule
w/o planar actions (WM pretrain)
& 13.39
& 4.55
& 56.1
& 47.7
& 53.1
& 43.0 \\
w/o source-type distinction
& 12.79
& 4.83
& 55.1
& 47.1
& 51.5
& 43.1 \\
\rowcolor{black!4}
\textbf{Full \sysname{}}
& \textbf{12.74}
& \textbf{4.57}
& \textbf{57.6}
& \textbf{48.5}
& \textbf{54.9}
& \textbf{45.5} \\
\bottomrule
\end{tabular}}
\caption{
Additional ablations of \sysname{} on R2R-CE \texttt{val\_unseen} under the seven-height evaluation protocol.
\emph{w/o planar actions (WM pretrain)} retrains ACLD on height-only transitions.
\emph{w/o source-type distinction} shares one embedding across all evidence source types.
Full \sysname{} is reproduced from the main paper.
TL, NE, Avg.\ SR, and Avg.\ SPL are averaged across all seven heights;
Severe SR and SPL are averaged over the four large offsets satisfying $|\delta h|\geq0.50$~m.
}
\label{tab:supp_additional_ablations}
\end{table}

As shown in \cref{tab:supp_additional_ablations}, both ablations underperform Full \sysname{}.
Removing planar actions from dynamics pretraining lowers Avg.\ SR/SPL from 57.6/48.5 to 56.1/47.7 and Severe SR/SPL from 54.9/45.5 to 53.1/43.0, indicating that jointly learning planar and vertical transitions yields a stronger height-conditioned dynamics model than height-only pretraining.
Sharing a single source-type embedding causes a larger drop, with Avg.\ SR/SPL falling to 55.1/47.1 and Severe SR/SPL to 51.5/43.1, showing that explicitly distinguishing observed evidence from imagined evidence remains important for reliable world-state construction.

\section{Qualitative Visualizations}
\label{sec:supp_visualization}

\begin{figure*}[t!]
\centering
\includegraphics[width=\textwidth]{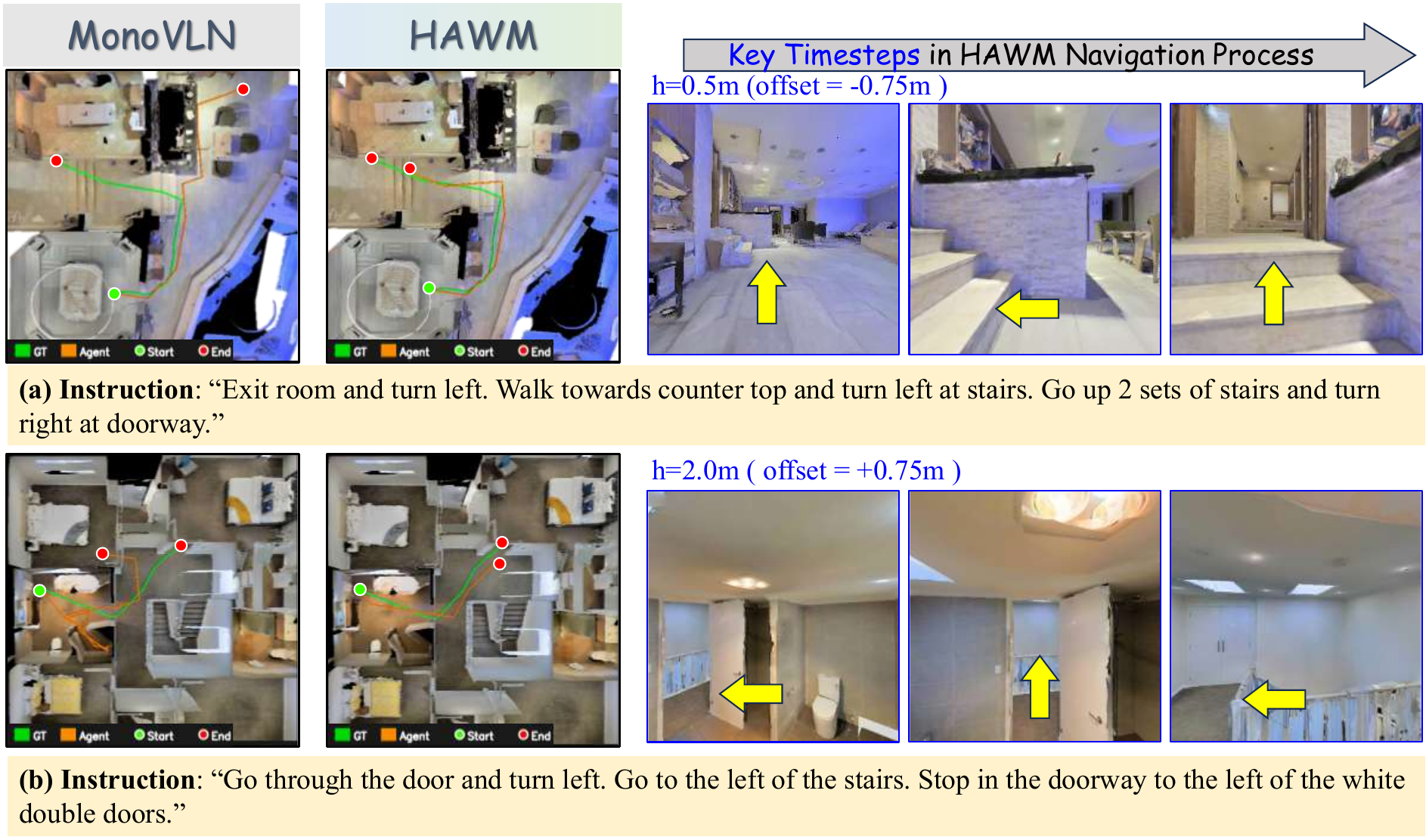}
\caption{
Qualitative trajectory comparison on R2R-CE \texttt{val\_unseen} under large
camera-height offsets.
Each example shows first-person observations at the evaluated height together
with the paths executed by the backbone and by \sysname{}.
}
\label{fig:supp_qual_traj}
\end{figure*}

This section provides qualitative visualizations that complement the
quantitative seven-height evaluation in the main paper.
We focus on how camera-height variation affects navigation behavior, and on
how \sysname{} improves robustness relative to the corresponding backbone
without height-aware world modeling.

\paragraph{Trajectory comparison under height shifts.}
\Cref{fig:supp_qual_traj} illustrates representative episodes on R2R-CE
\texttt{val\_unseen} under large camera-height offsets.
For each case, we show the instruction, the rendered first-person views at
the evaluated height, and the executed trajectories of the backbone and
\sysname{}.
When the camera is substantially raised or lowered, the backbone often
drifts from the instructed route, overshoots decision points, or terminates
prematurely.
In contrast, \sysname{} more consistently follows the intended path and
reaches the goal, which aligns with the larger gains observed on Severe SR
and Severe SPL.

\section{Real-World Deployment Protocol}
\label{sec:supp_real_world}

We evaluate monocular MonoVLN~\cite{monovln} and \sysname{} (MonoVLN) on a Unitree Go2 quadruped equipped with an Intel RealSense D435i RGB-D camera.
The camera is rigidly mounted, so its height is fixed; its optical center is approximately $0.42$\,m above the ground and thus differs from the simulator default height $h_0{=}1.25$\,m, inducing a natural camera-height mismatch more severe than any simulated downward offset in our protocol.
High-level waypoint / heading commands from the policy are sent to the vendor locomotion controller; no target-domain fine-tuning or additional multi-height sensing is used.
Following the MonoVLN baseline protocol, each episode begins with an open-loop $360^\circ$ spin for mapping ($12{\times}30^\circ$ turns with onboard correction but residual error); during navigation, commanded actions (e.g., turn $15^\circ$ or move forward $0.25$\,m) are likewise executed with hardware-level error, which is a realistic sim-to-real factor that may partly explain the low absolute success rates of both methods.

\paragraph{Scenes and matched trials.}
Experiments are conducted in three indoor scenes and one outdoor scene.
We define a shared pool of $60$ independent tasks (instructions and start--goal settings).
Each method executes every task once under the same scene conditions, yielding $60$ paired comparisons between MonoVLN and \sysname{} (MonoVLN).
\Cref{tab:supp_real_world} summarizes the quantitative outcomes.

\paragraph{Blind randomized scoring.}
Rollout videos from the two methods are anonymized and randomly shuffled before being presented to the scorer, who is unaware of the producing method.
That is, the rollout presentation order is randomized and the method identity is concealed.
The same scoring rubric is applied consistently across both methods and all repeated trials.
The scorer thus judges only the observed behavior, not the underlying policy.

\paragraph{Success criteria.}
Each trial is assigned to one of three categories:
\begin{itemize}
\item \textbf{Success:} the robot follows the instruction and intended route, reaches the destination, and stops there.
\item \textbf{Partial success:} the overall behavior is near-miss under one of the following cases:
(i)~the path is largely consistent with the instruction and the robot passes through the destination, but fails to stop;
(ii)~the robot reaches the destination, but the trajectory substantially deviates from the instruction (e.g., with excessive exploration); or
(iii)~the path is largely correct, yet the robot becomes stuck by an obstacle immediately before reaching the destination.
\item \textbf{Failure:} the path is incorrect and the robot does not reach the destination.
\end{itemize}

\paragraph{Logged materials.}
For each of the $60$ tasks, we record the language instruction, the executed action trajectory, egocentric first-person images, and a scene-level trajectory video.

\begin{table}[t]
\centering
\small
\setlength{\tabcolsep}{2.6pt}
\renewcommand{\arraystretch}{1.05}
\resizebox{\columnwidth}{!}{\begin{tabular}{lcccccc}
\toprule
Method
& \#Trials
& Succ.
& Partial
& Fail
& Succ.\ (\%)
& S+P (\%) \\
\midrule
MonoVLN
& 60
& 5
& 7
& 48
& 8.3
& 20.0 \\
\sysname{} (MonoVLN)
& 60
& 9
& 12
& 39
& 15.0
& 35.0 \\
\bottomrule
\end{tabular}}
\caption{
Real-world comparison on Unitree Go2 with an Intel RealSense D435i under a
platform-fixed camera height mismatched from $h_0{=}1.25$\,m.
S+P denotes the combined success and partial-success rate.
}
\label{tab:supp_real_world}
\end{table}

Of the 60 paired trials, strict success occurs on 4 trials for both methods, on 5 trials for \sysname{} only, and on 1 trial for MonoVLN only (exact McNemar $p=0.219$).
Counting success and partial success together, the corresponding counts are 10, 11, and 2 ($p=0.022$).

\ifSubfilesClassLoaded{    \bibliographystyle{aaai2027}
    \bibliography{main}

@String(ICCV  = {Int. Conf. Comput. Vis.})

@String(ECCV  = {Eur. Conf. Comput. Vis.})

@String(ICCV  = {ICCV})

@String(ECCV  = {ECCV})

@inproceedings{vlnce,
  title={Beyond the Nav-Graph: Vision and Language Navigation in Continuous Environments},
  author={Krantz, Jacob and Wijmans, Erik and Majumdar, Arjun and Batra, Dhruv and Lee, Stefan},
  booktitle={European Conference on Computer Vision (ECCV)},
  year={2020}
}

@inproceedings{habitat,
  title={Habitat: A platform for embodied AI research},
  author={Savva, Manolis and Kadian, Abhishek and Maksymets, Oleksandr and Zhao, Yili and Wijmans, Erik and Jain, Bhavana and Straub, Julian and Liu, Jia and Koltun, Vladlen and Malik, Jitendra and others},
  booktitle={Proceedings of the IEEE/CVF International Conference on Computer Vision},
  pages={9339--9347},
  year={2019}
}

@inproceedings{mp3d,
  title={Matterport3D: Learning from RGB-D data in indoor environments},
  author={Chang, Angel and Dai, Angela and Funkhouser, Thomas and Halber, Maciej and Niessner, Matthias and Savva, Manolis and Song, Shuran and Zeng, Andy and Zhang, Yinda},
  booktitle={International Conference on 3D Vision (3DV)},
  pages={667--676},
  year={2017}
}

@article{rxr,
  title={Room-across-room: Multilingual vision-and-language navigation with dense spatiotemporal grounding},
  author={Ku, Alexander and Anderson, Peter and Patel, Roma and Ie, Eugene and Baldridge, Jason},
  journal={arXiv preprint arXiv:2010.07954},
  year={2020}
}

@article{navmorph,
  title={NavMorph: A Self-Evolving World Model for Vision-and-Language Navigation in Continuous Environments},
  author={Yao, Xuan and Gao, Junyu and Xu, Changsheng},
  journal={arXiv preprint arXiv:2506.23468},
  year={2025}
}

@inproceedings{Liu2021VisionLanguageNW,
  title={Vision-language navigation with random environmental mixup},
  author={Liu, Chong and Zhu, Fengda and Chang, Xiaojun and Liang, Xiaodan and Ge, Zongyuan and Shen, Yi-Dong},
  booktitle={Proceedings of the IEEE/CVF International Conference on Computer Vision},
  pages={1644--1654},
  year={2021}
}

@inproceedings{envedit,
  title={EnvEdit: Environment editing for vision-and-language navigation},
  author={Li, Jialu and Tan, Hao and Bansal, Mohit},
  booktitle={Proceedings of the IEEE/CVF Conference on Computer Vision and Pattern Recognition},
  pages={15407--15417},
  year={2022}
}

@article{bevbert,
  title={BEVBert: Multimodal map pre-training for language-guided navigation},
  author={An, Dong and Qi, Yuankai and Li, Yangguang and Huang, Yan and Wang, Liang and Tan, Tieniu and Shao, Jing},
  journal={arXiv preprint arXiv:2212.04385},
  year={2022}
}

@article{etpnav,
  title={ETPNav: Evolving topological planning for vision-language navigation in continuous environments},
  author={An, Dong and Wang, Hanqing and Wang, Wenguan and Wang, Zun and Huang, Yan and He, Keji and Wang, Liang},
  journal={IEEE Transactions on Pattern Analysis and Machine Intelligence},
  year={2024},
  publisher={IEEE}
}

@article{3dff,
  title={Sim-to-Real Transfer via 3D Feature Fields for Vision-and-Language Navigation},
  author={Wang, Zihan and Li, Xiangyang and Yang, Jiahao and Liu, Yeqi and Jiang, Shuqiang},
  journal={arXiv preprint arXiv:2406.09798},
  year={2024}
}

@article{Huang2025MobileVLAR1RV,
  title={MobileVLA-R1: Reinforcing Vision-Language-Action for Mobile Robots},
  author={Huang, Ting and Li, Dongjian and Yang, Rui and Zhang, Zeyu and Yang, Zida and Tang, Hao},
  journal={arXiv preprint arXiv:2511.17889},
  year={2025}
}

@article{sadeghi2016cad2rl,
  title={Cad2rl: Real single-image flight without a single real image},
  author={Sadeghi, Fereshteh and Levine, Sergey},
  journal={arXiv preprint arXiv:1611.04201},
  year={2016}
}

@inproceedings{chattopadhyay2021robustnav,
  title={Robustnav: Towards benchmarking robustness in embodied navigation},
  author={Chattopadhyay, Prithvijit and Hoffman, Judy and Mottaghi, Roozbeh and Kembhavi, Aniruddha},
  booktitle={Proceedings of the IEEE/CVF International Conference on Computer Vision},
  pages={15691--15700},
  year={2021}
}

@article{eftekhar2024ring,
  title={The one ring: a robotic indoor navigation generalist},
  author={Eftekhar, Ainaz and Hendrix, Rose and Weihs, Luca and Duan, Jiafei and Caglar, Ege and Salvador, Jordi and Herrasti, Alvaro and Han, Winson and VanderBil, Eli and Kembhavi, Aniruddha and others},
  journal={arXiv preprint arXiv:2412.14401},
  year={2024}
}

@article{kadian2020sim2real,
  title={Sim2real predictivity: Does evaluation in simulation predict real-world performance?},
  author={Kadian, Abhishek and Truong, Joanne and Gokaslan, Aaron and Clegg, Alexander and Wijmans, Erik and Lee, Stefan and Savva, Manolis and Chernova, Sonia and Batra, Dhruv},
  journal={IEEE Robotics and Automation Letters},
  volume={5},
  number={4},
  pages={6670--6677},
  year={2020},
  publisher={IEEE}
}

@article{etpr1,
  title={ETP-R1: Evolving Topological Planning with Reinforcement Fine-tuning for Vision-Language Navigation in Continuous Environments},
  author={Ye, Shuhao and Mao, Sitong and Cui, Yuxiang and Yu, Xuan and Zhai, Shichao and Chen, Wen and Zhou, Shunbo and Xiong, Rong and Wang, Yue},
  journal={arXiv preprint arXiv:2512.20940},
  year={2025}
}

@article{uninavid,
    title={Uni-NaVid: A Video-based Vision-Language-Action Model for Unifying Embodied Navigation Tasks},
    author={Zhang, Jiazhao and Wang, Kunyu and Wang, Shaoan and Li, Minghan and Liu, Haoran and Wei, Songlin and Wang, Zhongyuan and Zhang, Zhizheng and Wang, He},
    journal={Robotics: Science and Systems},
    year={2025}
}

@article{janusvln,
  title={JanusVLN: Decoupling Semantics and Spatiality with Dual Implicit Memory for Vision-Language Navigation},
  author={Shuang Zeng and Dekang Qi and Xinyuan Chang and Feng Xiong and Shichao Xie and Xiaolong Wu and Shiyi Liang and Mu Xu and Xing Wei},
  journal={ArXiv},
  year={2025},
  volume={abs/2509.22548}
}

@inproceedings{g3d,
  title={{g3D-LF}: Generalizable {3D}-Language Feature Fields for Embodied Tasks},
  author={Wang, Zihan and Lee, Gim Hee},
  booktitle={Proceedings of the Computer Vision and Pattern Recognition Conference},
  pages={14191--14202},
  year={2025}
}

@article{navida,
  title={{\textsc{NaVIDA}}: Vision-Language Navigation with Inverse Dynamics Augmentation},
  author={Weiye Zhu and Zekai Zhang and Xiangchen Wang and Hewei Pan and Teng Wang and Tiantian Geng and Rongtao Xu and Feng Zheng},
  journal={ArXiv},
  year={2026},
  volume={abs/2601.18188}
}

@article{p3nav,
  title={P3Nav: A Unified Framework for Embodied Navigation Integrating Perception, Planning, and Prediction},
  author={Yufeng Zhong and Chengjian Feng and Feng Yan and Fanfan Liu and Liming Zheng and Lin Ma},
  journal={ArXiv},
  year={2025},
  volume={abs/2503.18525}
}

@article{navforesee,
  title={NavForesee: A Unified Vision-Language World Model for Hierarchical Planning and Dual-Horizon Navigation Prediction},
  author={Fei Liu and Shichao Xie and Minghua Luo and Zedong Chu and Junjun Hu and Xiaolong Wu and Mu Xu},
  journal={ArXiv},
  year={2025},
  volume={abs/2512.01550}
}

@article{issac,
  title={Isaac Lab: A GPU-Accelerated Simulation Framework for Multi-Modal Robot Learning},
  author={Mayank Mittal and others},
  journal={arXiv preprint arXiv:2511.04831},
  year={2025},
  url={https://arxiv.org/abs/2511.04831}
}

@InProceedings{scalevln,
    author    = {Wang, Zun and Li, Jialu and Hong, Yicong and Wang, Yi and Wu, Qi and Bansal, Mohit and Gould, Stephen and Tan, Hao and Qiao, Yu},
    title     = {Scaling Data Generation in Vision-and-Language Navigation},
    booktitle = {ICCV 2023},
    year      = {2023}
}

@article{vlnverse,
  title={VLNVerse: A Benchmark for Vision-Language Navigation with Versatile, Embodied, Realistic Simulation and Evaluation},
  author={Sihao Lin and Zerui Li and Xunyi Zhao and Gengze Zhou and Liuyi Wang and Rong Wei and Rui Tang and Juncheng Li and Hanqing Wang and Jiangmiao Pang and Anton van den Hengel and Jiajun Liu and Qi Wu},
  journal={ArXiv},
  year={2025},
  volume={abs/2512.19021},
  url={https://api.semanticscholar.org/CorpusID:284077400}
}

@inproceedings{vlnpe,
  title={Rethinking the Embodied Gap in Vision-and-Language Navigation: A Holistic Study of Physical and Visual Disparities},
  author={Wang, Liuyi and Xia, Xinyuan and Zhao, Hui and Wang, Hanqing and Wang, Tai and Chen, Yilun and Liu, Chengju and Chen, Qijun and Pang, Jiangmiao},
  booktitle={Proceedings of the IEEE/CVF International Conference on Computer Vision (ICCV)},
  pages={9455--9465},
  year={2025}
}

@article{vjepa2_1,
  title={V-JEPA 2.1: Unlocking Dense Features in Video Self-Supervised Learning},
  author={Mur-Labadia, Lorenzo and Muckley, Matthew and Bar, Amir and Assran, Mahmoud and
Sinha, Koustuv and Rabbat, Michael and LeCun, Yann and Ballas, Nicolas and Bardes, Adrien},
  journal={arXiv preprint arXiv:2603.14482},
  year={2026}
}

@inproceedings{dreamerv2,
  title={Mastering {Atari} with Discrete World Models},
  author={Hafner, Danijar and Lillicrap, Timothy and Norouzi, Mohammad and Ba, Jimmy},
  booktitle={International Conference on Learning Representations},
  year={2021}
}

@article{monovln,
  title={monoVLN: Bridging the Observation Gap between Monocular and Panoramic Vision and Language Navigation},
  author={Renjie Lu and Yu Zhou and Hao Cheng and Jingke Meng and Wei-Shi Zheng},
  journal={2025 IEEE/CVF International Conference on Computer Vision (ICCV)},
  year={2025},
  pages={9477-9486},
  url={https://api.semanticscholar.org/CorpusID:284549415}
}

@article{beea,
  title={Building Embodied EvoAgent: A Brain-inspired Paradigm for Bridging Multimodal Large Models and World Models},
  author={Junyu Gao and Xuan Yao and Yong Rui and Chang-Sheng Xu},
  journal={Proceedings of the 33rd ACM International Conference on Multimedia},
  year={2025},
  url={https://api.semanticscholar.org/CorpusID:282394351}
}

@article{sc2wm,
  title={SC2-WM: A Self-Correcting World Model with Closed-Loop Feedback for Vision-and-Language Navigation in Continuous Environments},
  author={Xuan Yao and Yu-Ze Zhu and Junyu Gao and Zongmeng Wang and Chang-Sheng Xu},
  journal={ArXiv},
  year={2026},
  volume={abs/2608.07548},
  url={https://api.semanticscholar.org/CorpusID:290984251}
}

@article{yao2026causal,
  title={Toward a Causally-Inspired Evolving World Model for Vision-and-Language Navigation in Continuous Environments},
  author={Xuan Yao and Junyu Gao and Chang-Sheng Xu},
  journal={IEEE Transactions on Pattern Analysis and Machine Intelligence},
  year={2026},
  volume={48},
  pages={15648-15664},
  url={https://api.semanticscholar.org/CorpusID:291576977}
}

@inproceedings{fstta,
  title={Fast-Slow Test-Time Adaptation for Online Vision-and-Language Navigation},
  author={Junyu Gao and Xuan Yao and Chang-Sheng Xu},
  booktitle={International Conference on Machine Learning},
  year={2023},
  url={https://api.semanticscholar.org/CorpusID:265351714}
}

@article{gao2024tcpl,
  title={Learning Transferable Conceptual Prototypes for Interpretable Unsupervised Domain Adaptation},
  author={Junyu Gao and Xinhong Ma and Chang-Sheng Xu},
  journal={IEEE Transactions on Image Processing},
  year={2023},
  volume={33},
  pages={5284-5297},
  url={https://api.semanticscholar.org/CorpusID:263909532}
}
    \end{document}
}{}

\end{document}